\documentclass{article}

\usepackage{arxiv}

\usepackage[utf8]{inputenc} 
\usepackage[T1]{fontenc}    
\usepackage{hyperref}       
\usepackage{url}            
\usepackage{booktabs}       
\usepackage{amsfonts}       
\usepackage{nicefrac}       
\usepackage{microtype}      
\usepackage{lipsum}		
\usepackage{graphicx}
\usepackage{natbib}
\usepackage{doi}
\usepackage{amsmath}
\usepackage{amssymb}
\usepackage{amsthm}

\usepackage{algorithm}
\usepackage{algpseudocode}

\usepackage{graphicx}
\usepackage{booktabs}

\title{Beyond Expensive Simulations: Trustworthy Machine Learning Surrogates for Scalable Geophysical Predictions}

\author{
Justin Seby \\
Biomimetics and Intelligent Systems Group\\
University of Oulu\\
Pentti Kaiteran katu 1\\
90570 Oulu, Finland\\
\texttt{justin.seby@ki.se}
\And
Jarkko Okkonen \\
Geological Survey of Finland\\
Teknologiakatu 7\\
67101 Kokkola, Finland\\
\texttt{jarkko.okkonen@gtk.fi}
\And
Jaakko Suutala \\
Biomimetics and Intelligent Systems Group\\
University of Oulu\\
Pentti Kaiteran katu 1\\
90570 Oulu, Finland\\
\texttt{Jaakko.Suutala@oulu.fi}
}

\date{}

\renewcommand{\shorttitle}{\textit{arXiv} Template}

\hypersetup{
pdftitle={A template for the arxiv style},
pdfsubject={q-bio.NC, q-bio.QM},
pdfauthor={David S.~Hippocampus, Elias D.~Striatum},
pdfkeywords={First keyword, Second keyword, More},
}

\begin{document}
\maketitle

\begin{abstract}
This study investigates the development and evaluation of statistical machine learning surrogates to accelerate computationally expensive numerical simulations in geophysics. We focus on creating surrogates capable of predicting soil temperature profiles at various depths. To assess model reliability, we explore predictive uncertainty using Gaussian Processes and Monte Carlo Dropout with multilayer perceptrons. We implement active learning using two complementary strategies: one driven by model uncertainty and the other by acquisition functions. These methods aim to strategically select the most informative training points, thereby reducing labeling effort while improving model performance. To address scalability, we apply both GPs and MLPs for spatial interpolation and extrapolation. By comparing surrogate model performance to the original simulator in terms of accuracy and computational efficiency, this research provides insights into improving the speed and reliability of geophysical simulations.
\end{abstract}


\section{Introduction}
\label{sec:introduction}
Understanding complex environmental phenomena, such as climate change, requires precise modeling of Earth’s natural systems, where various processes are inherently interconnected. Geophysical simulations play a crucial role by capturing the dynamic interplay between these processes, such as atmospheric circulation, ocean currents, and land-surface interactions, providing critical insights into their combined effects. However, these simulations come with their own set of challenges \cite{10.1093/gji/ggac122}. Some of the most significant problems are the high cost and computational requirements of conventional physics-based simulations. These have been a bottleneck, restricting their application in large-scale research and real-time decision-making \cite{smith2001keno21}. To address this limitation, this research focuses on exploring the potential of machine learning (ML) -based surrogate models \cite{seby2023machine} as efficient alternatives to these computationally expensive simulations. By leveraging the capabilities of ML, the aim is to develop accurate and computationally efficient models that can better handle the demands of large-scale studies.  Although traditional simulations are accurate, their computational complexity often makes them impractical for scenarios requiring immediate and efficient results. Balancing accuracy and computational efficiency has thus led to the exploration of surrogate models.

Surrogate models \cite{viana:hal-03324358}, also known as emulators, represent a paradigm shift in geophysical simulations. They utilize ML algorithms to learn the complex relationships between input variables and desired outputs captured by traditional simulations. This allows surrogate models to provide faster and more adaptable predictions compared to their computationally intensive counterparts. The key advantage lies in their ability to achieve a balance between accuracy and efficiency, making them suitable for various geophysical applications. This research focuses on developing and evaluating statistical machine learning-based surrogate models, specifically multilayer perceptrons (MLPs) \cite{zhang2023surrogate} and Gaussian processes (GPs) \cite{MARREL2024110094}, to enhance the efficiency of computationally intensive numerical geophysical simulations. GPs are known for their non-parametric nature and flexibility, making them suitable for predicting complex relationships in geophysical data. They provide point predictions and offer uncertainty estimates \cite{jung2021confidence}, which is crucial in geophysical applications where understanding the variability and reliability of predictions is essential. On the other hand, MLPs, a type of artificial neural network, excel at learning complex patterns and non-linear dependencies in the data. In this research, MLPs enhance the predictive power of the surrogate models, particularly in scenarios with intricate relationships between input features and soil temperature at various depths. These models are analyzed for their ability to approximate solutions, estimate prediction uncertainty, and generalize to new measurements and conditions. Surrogate models aim to provide quick and computationally efficient approximations of outcomes from demanding simulations. The primary goal is to establish accurate models for predicting soil temperature at various depths, from 5 cm to 200 cm, by developing surrogate models that closely reflect actual soil temperature conditions.

Previous research has explored machine learning approaches for soil temperature prediction with varying success across different depths. Wang et al. \cite{Wang2021} employed MLPs to predict soil temperatures to different soil depths (5cm, 10cm, and 15cm), achieving good accuracy. More recently, Zhang et al. \cite{Zhang2025} demonstrated a good performance of Gaussian process regression in soil moisture prediction across multiple depths (0-100 cm), achieving remarkable accuracy (R² greater than 0.95), though without exploring the uncertainty quantification capabilities inherent to GP models. Our work addresses these crucial gaps by developing a comprehensive framework that integrates uncertainty quantification with active learning strategies across an extended range of soil depths (5-200 cm). Unlike previous studies that focused on either limited depth ranges or overlooked uncertainty estimation, we systematically evaluate both MLP and GP models for their predictive accuracy and uncertainty quantification capabilities throughout the entire soil profile. Furthermore, we demonstrate how active learning can reduce the computational burden of traditional physics-based simulations while maintaining comparable accuracy. By combining these approaches, our methodology offers a novel solution for efficiently modeling complex soil temperature dynamics in subarctic conditions, with a framework that could potentially be adapted to other geophysical contexts.

The study relies on the Amanzi-ATS \cite{coon2019ats} simulator for its data foundation. This software tool is widely used in geophysics and hydrology research to model subsurface flow and transport processes. The ground truth data is gathered meticulously through manual efforts and the use of various equipment, such as drilling, logging, and sampling. The labeled dataset encompasses a wide range of settings and input values, generated from both the simulator and ground truth data. These settings include different soil types, vegetation, and climate conditions. 

\begin{figure}[!htbp]
    \centering
    \includegraphics[width=0.3\linewidth]{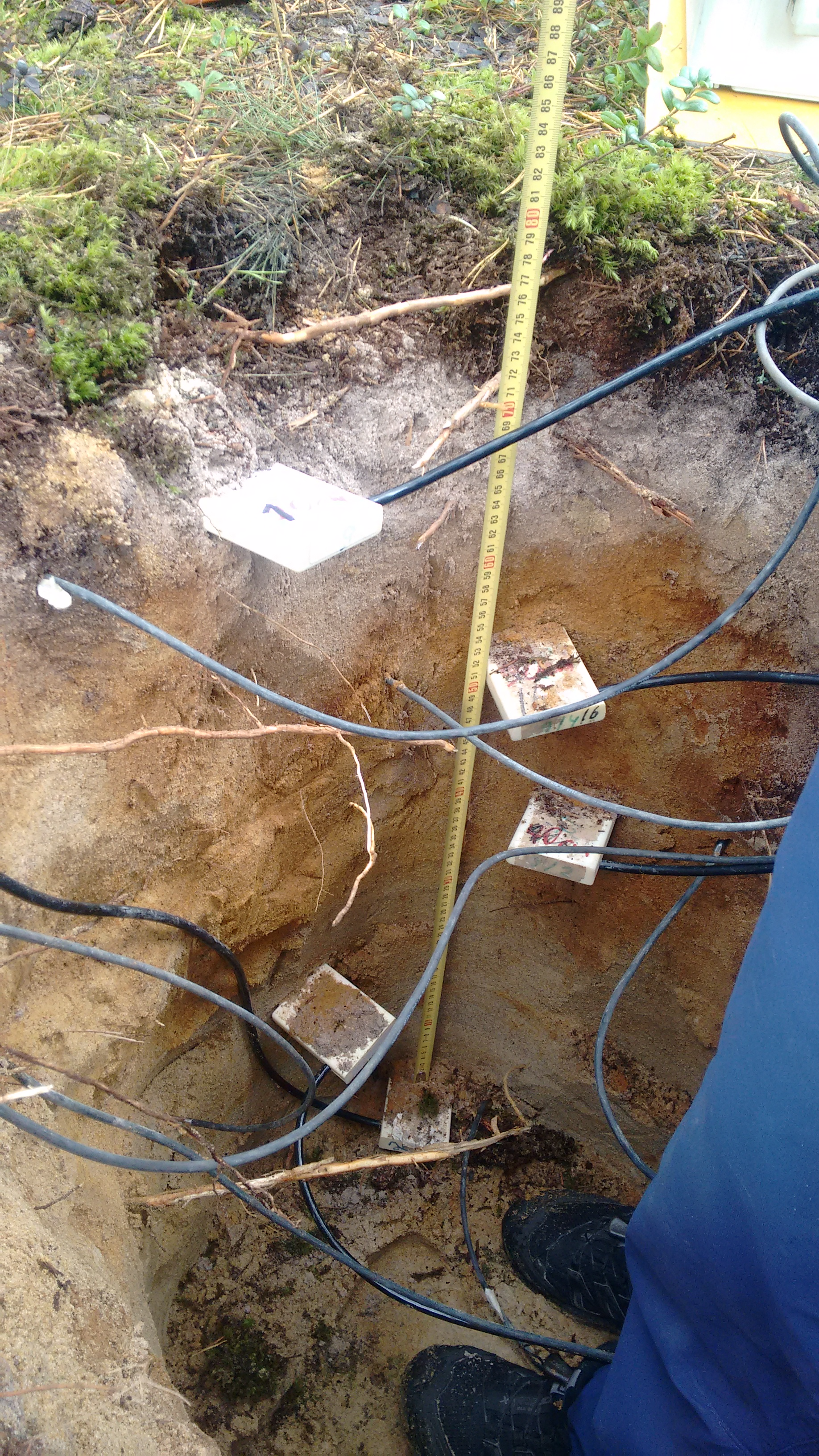}
    \caption{Soil temperature data collection from Karhinkangas, Kokkola.}
    \label{fig:fig1}
\end{figure}
Figure \ref{fig:fig1} depicts the data collection process from Karhinkangas, Finland (WGS84: $63^\circ57'$ N; $23^\circ35'$ E) \cite{doi:10.1061/JHYEFF.HEENG-5842}, where monitoring wells and sensors have been installed to gather data on air temperature, wind speed, and relative humidity. Field experiments have also been conducted to measure water fluxes and soil water content. This dataset is used to train surrogate models, which enables an assessment of their computation times and accuracy compared to the simulator under existing simulation conditions. The goal is to seamlessly integrate these surrogate models into the existing framework, replacing current methods to significantly enhance the effectiveness of numerical simulations in geophysics. These models are expected to speed up the simulation process and reduce computational costs, while the simulator will be used to validate the surrogate models under extreme conditions.
In essence, this approach offers a two-pronged benefit: reducing computational costs associated with simulations and expediting the overall simulation process. This paves the way for faster and more extensive geophysical investigations. This study aims to tackle key challenges in geophysical simulations by making the following core contributions:
\begin{itemize}
    \item \textbf{Surrogate Model Design and Performance}:
    \begin{itemize}
        \item \textbf{Designing High-Speed Emulators for Geophysical Modeling}: This research thrust focuses on creating surrogate models that can accurately replicate the outputs of complex geophysical simulators, but with significantly faster computation times.
        \item \textbf{Accuracy and Robustness}: We will evaluate the accuracy, uncertainty estimation capabilities, and robustness of these surrogate models within a specific geophysical scenario. This includes assessing their performance against the original Amanzi-ATS simulator under the defined conditions.
        \item \textbf{Computational Efficiency and Model Selection}: We will investigate techniques to optimize the computational efficiency of surrogate models, including feature selection and engineering methods. We will compare the performance of popular machine learning models like Multilayer perceptrons and Gaussian processes against the simulator in terms of accuracy and speed. Additionally, we will explore the potential of other models like long-short-term memory (LSTM) networks and Random forest for comparative analysis.
    \end{itemize}
        \item \textbf{Active Learning for Uncertainty Management}:
    \begin{itemize}
        \item \textbf{Optimal Exploration with Uncertainty}: This research direction delves into active learning strategies that leverage surrogate model uncertainty to guide data collection efforts. The goal is to strategically select the most informative input data points for training, ultimately leading to more efficient model development in the case of computationally costly simulations.
        \item \textbf{Uncertainty Prediction in Time Series}: We will conduct a comprehensive investigation into the effectiveness of advanced machine learning models, particularly Gaussian processes and multilayer perceptrons with Monte Carlo dropout, for predicting uncertainties in geophysical time series data. This study will assess their ability to deliver accurate predictions alongside reliable uncertainty estimates. We aim to uncover the strengths and weaknesses of these models in handling the inherent challenges associated with time series data. The findings will provide valuable insights for practitioners on how to effectively leverage these methodologies, especially in situations where precise and well-calibrated uncertainty predictions are critical.
        \item \textbf{Active Learning Strategies}: This research will explore how different acquisition functions and uncertainty can be employed to improve the effectiveness of active learning for time series data applications.
    \end{itemize}
        \item \textbf{Generalizability and Scalability: Interpolation and Extrapolation}
    \begin{itemize}
        \item We will investigate the capabilities of multilayer perceptrons for interpolating and extrapolating beyond the range of data used for training the surrogate models. This will assess the generalizability of these models to unseen geophysical scenarios.
    \end{itemize}
\end{itemize}
In this paper, our focus is on the use of trustworthy machine learning surrogates, specifically MLPs and GPs, to provide scalable and reliable predictions. We emphasize the rationale behind each methodological choice and introduce transparency in our approach, ensuring that each step is clearly justified and its benefits are highlighted. This includes detailed discussions on model generation, hyperparameter tuning, predictive uncertainty estimation, active learning, and both interpolation and extrapolation, underscoring their significance in enhancing the accuracy and efficiency of geophysical simulations.

\section{Literature review}
\label{sec:LiteratureReview}
Surrogate modelling has become a crucial technique for dealing with the computational challenges of complex numerical simulations in various scientific fields \cite{ZHOU2020112906}. Initially used to estimate expensive and time-consuming simulations, surrogate models have advanced with the introduction of machine learning techniques, allowing for more accurate and efficient predictions. This literature review explores the historical background and progression of surrogate modelling, focusing on the most prominent areas we cover in this paper. It comprehensively examines their application across diverse areas, including water quality \cite{ZHANG2022116914}, groundwater flow \cite{JIANG2021125955},soil temperature prediction \cite{TAGHIZADEHMEHRJARDI2022116094} and other geophysical models. Additionally, this review delves into the critical aspects of uncertainty quantification and active learning, highlighting their significance in enhancing model reliability and performance.

Surrogate modelling is a technique that approximates complex model outputs using simpler, computationally efficient models. It has its roots in both data-driven and projection-based approaches. Data-driven surrogates \cite{MISENER2023108411} rely on empirical approximations calibrated on input-output pairs from the complex models, often referred to as snapshots. These methods contain a range of techniques, including response surface methods \cite{KIM202369}, statistical approaches \cite{QI2023112085}, and various black box models \cite{Lataniotis_2020}. On the other hand, projection-based methods reduce the dimensionality of the governing equations by projecting them onto a subspace characterized by orthonormal basis vectors. This category includes reduced order, reduced basis, and model reduction methods. Techniques such as Proper Orthogonal Decomposition \cite{10.1115/1.4063519}, Karhunen-Loève expansion \cite{Luthen2022}, proper generalized decomposition \cite{IM2021114030}, Krylov subspace method \cite{LI2019312}, dynamic mode decomposition \cite{Hess2023} has been applied. Table \ref{tab:related_work}, provides a summary of the main articles on the types of surrogate models and methods.
\begin{table}
\caption{Summary of core papers for types of surrogate models and methods}
\centering
\begin{tabular}{p{3.5cm} p{7cm} p{3cm}}
\toprule
\textbf{Method \& Reference} & \textbf{Primary Contributions} & \textbf{Challenges} \\
\midrule

Data-driven surrogates \cite{MISENER2023108411}
& Focuses on integrating surrogates into process optimization, considering robustness to uncertainties and extrapolation capabilities.
& Integration challenges with existing process systems; uncertainty quantification complexities \\

Data-driven (response surface methods) \cite{KIM202369}
& Proposes a framework for sensitivity analysis and design optimization using Latin hypercube sampling to address medical waste shredder systems.
& Limited accuracy for highly nonlinear systems; computational cost of sampling \\

Data-driven (statistical approaches) \cite{QI2023112085}
& Develops a statistical-stochastic modeling strategy to predict mean and variance responses under different conditions, addressing non-stationary dynamics.
& Requires large datasets for accurate modeling; sensitivity to outliers \\

Data-driven (black box models) \cite{Lataniotis_2020}
& Extends surrogate modeling to high dimensions through supervised dimensionality reduction, enhancing applicability in complex systems.
& Limited interpretability; difficulty in validating model behavior \\

Projection-based (Proper Orthogonal Decomposition) \cite{10.1115/1.4063519}
& Uses POD-based surrogate modeling to approximate nonlinear responses in aeroengine dynamics, focusing on unbalance responses.
& Computational expense in basis construction; sensitivity to parameter variations \\

Projection-based (Karhunen-Loève expansion) \cite{Luthen2022}
& Introduces a spectral surrogate model using trajectory samples for stochastic simulators, facilitating the analysis of complex systems.
& Complex implementation; high memory requirements for large-scale systems \\

Projection-based (Generalized decomposition) \cite{IM2021114030}
& Combines LSTM neural networks with proper orthogonal decomposition to model elasto-plastic behavior in large-scale FE models.
& Training instability; computational overhead in neural network integration \\

Projection-based (Krylov subspace method) \cite{LI2019312}
& Utilizes an adaptive SVD-Krylov reduced order model for structural optimization, integrating IGABEM for enhanced geometric accuracy.
& Convergence issues for complex geometries; stability concerns in adaptation \\

\textbf{Our approach: Data-driven (active learning with uncertainty-aware prediction)}
& Develops predictive surrogate models using Gaussian processes and MLP for accurate soil temperature forecasting at various depths. Integrates active learning to minimize required training data while maintaining predictive accuracy. Provides quantified uncertainty estimates for risk-aware decision support in geophysical applications.
& Balancing exploration/exploitation in active learning sampling; maintaining prediction accuracy while quantifying uncertainty \\

\bottomrule
\end{tabular}
\label{tab:related_work}
\end{table}

The use of surrogate modeling spans various scientific and engineering fields, each with its own set of challenges and needs. This section delves into the various applications of surrogate models, emphasizing their contribution to improving predictive accuracy and computational efficiency. In a recent study, Zhang and Thorburn \cite{ZHANG2022116914} proposed a deep surrogate model (DSM) with spatiotemporal awareness to estimate water quality variables accurately. The DSM uses a stacked denoising autoencoder to pull out features from raw sensor data and combines temporal and ancillary info to improve the model's performance. Also, they added a domain adaptation layer to deal with differences in the monitoring stations' locations. Their experiments showed that the DSM is better at predicting nitrate concentration than five other methods, which could be a valuable tool for estimating water quality in extensive monitoring networks. Jiang et al. \cite{JIANG2021125955} have developed a new two-stage surrogate model-assisted Bayesian framework for identifying groundwater contaminant sources, which is essential for effective remediation efforts. This framework uses an adaptive update feedback process to create a locally precise surrogate model, replacing complex multiphase flow models. To improve efficiency, the researchers have integrated the multiobjective feasibility-enhanced particle swarm optimization (MOFEPSO) algorithm to set initial contaminant source parameters for Markov chain Monte Carlo (MCMC) simulations. This model significantly improved accuracy during tests, accomplishing 71.3\% better than the old method. Lauzon \cite{LAUZON2024104726} introduces a U-Net surrogate model coupled with a geostatistical spectral algorithm to efficiently characterize hydrogeological parameters crucial for understanding complex aquifer systems and assessing associated uncertainties. The surrogate model replaces traditional, time-consuming forward models, significantly reducing computational time while accurately quantifying uncertainties related to hydraulic conductivity, boundary conditions, specific storage, and pumping rates.

Active learning is a powerful strategy that can improve the efficiency and accuracy of surrogate modelling, especially when data acquisition is expensive or time-consuming. Recent studies have significantly contributed to developing and improving active learning methodologies in this context.

In a study by Diaw et al., \cite{PhysRevE.102.023310} a multiscale approach that combines molecular dynamics (MD) with kinetic theory (KT) was presented to model plasma flows in high-energy-density experiments. The computational burden of MD simulations was reduced using active learning, where neural networks were trained on MD data from a randomly sampled subset of the parameter space. This method significantly reduces costs and allows for investigating Coulomb coupling physics across various temperatures and densities, demonstrating substantial computational gains over traditional kinetic-MD approaches. An, Park, and Kim \cite{An_Park_Kim_2024} have developed a new active learning algorithm using a Gaussian process surrogate model and a principal neural network learner. This method sidesteps the need to retrain the neural network with each new data point by consistently updating the surrogate model. Experiments on standard datasets demonstrate that this approach significantly improves performance, matching or even exceeding the effectiveness of current techniques by reducing unnecessary sampling and optimizing the labelling process. Gorissen et al. \cite{Gorissen2009} discuss an integrated global surrogate modelling methodology for regression and active learning. Their approach automates the creation of surrogate models, facilitating their use in various applications, from optimization to sensitivity analysis. The methodology combines insights from distributed systems, artificial intelligence, and modelling \& simulation, demonstrating its versatility and effectiveness through multiple examples. This work underscores the importance of minimizing expensive simulations while maintaining model accuracy.

In their work, Wang, Jin, and Doherty \cite{7955012} propose a surrogate-assisted particle swarm optimization (PSO) algorithm that integrates committee-based active learning (CAL). This approach aims to tackle the high computational cost of function evaluations in real-world optimization problems by implementing a global model management strategy. The algorithm switches between global searches using a surrogate ensemble and local searches around the best solutions identified so far. Experimental results on benchmark problems and an airfoil design problem show that this method generates competitive solutions within a limited computational budget, demonstrating its effectiveness in high-dimensional optimization tasks.

Extrapolation and interpolation are important techniques in surrogate modeling, especially for handling complex, high-dimensional data in different fields. Several studies have shown innovative approaches to improve these techniques, leading to increased model accuracy and efficiency. In 2013, Boopathy and Rumpfkeil \cite{Boopathy2013} presented a Kriging surrogate model enhanced with Multivariate Interpolation and Regression (MIR). This model utilizes a dynamic training point selection strategy where MIR serves as a local surrogate model guiding the construction of the global Kriging surrogate model. The study demonstrated that the MIR-enhanced Kriging surrogate outperforms traditional Kriging surrogates and a previously enhanced version using Dutch Interpolation for various dimensional test functions. The initial results suggest that this approach holds promise for constructing high-fidelity surrogate models using variable-fidelity data. In the same year, Zhan, Fu, and Yang \cite{Zhan2013} explored stochastic model interpolation and extrapolation methods specifically for vehicle design. They addressed the challenge of high computational cost in vehicle design simulations by employing surrogate models that can interpolate and extrapolate the simulation results. Their approach involved the use of advanced statistical methods to ensure that the surrogate models can accurately predict the performance of vehicle designs under various conditions, significantly reducing the need for exhaustive simulations. Taghizadeh-Mehrjardi et al. (2022) proposed a novel strategy \cite{TAGHIZADEHMEHRJARDI2022116094} for digital soil mapping (DSM) focused on predicting soil classes in unvisited areas. The study compared a semi-supervised learning (SSLR→T) approach with a supervised learning (SLR→T) approach for extrapolating soil information. The SSLR→T method, which leverages covariate information from both reference and target areas, outperformed the SLR→T method in terms of accuracy and uncertainty reduction. This approach demonstrated the potential of semi-supervised learning in improving the generalization power of DSM models for spatial extrapolation. Zhang, Kim, and Haftka \cite{10.1115/1.4044432} introduced an adaptive sampling scheme for general surrogates based on the interquartile range (IQR). This method involved developing multiple submodels through a leave-samples-out (LSO) process, similar to cross-validation, to estimate prediction uncertainty. New samples were iteratively added at points with the maximum IQR, enhancing the exploration of the design space. The scheme was tested with various surrogate models, including kriging, radial basis functions, and neural networks, showing improved accuracy and robustness over traditional sampling methods. This adaptive approach effectively balanced accuracy and computational efficiency, making it suitable for high-dimensional design problems.

In contrast to previous studies that have focused on enhancing surrogate models through various active learning strategies and interpolation /extrapolation techniques, our work brings several novel contributions to the table. First, we specifically target the application of these methods to geophysical simulations, which has unique challenges due to the high variability and complexity of soil temperature profiles. Second, our approach emphasizes the integration of active learning with uncertainty quantification, which not only improves model performance but also ensures reliability by quantifying predictive uncertainties. Third, we leverage advanced supervised regression models, such as Gaussian processes, to enhance the scalability and accuracy of spatial interpolation and extrapolation.

Moreover, our study addresses the computational burden associated with high -fidelity simulations by employing a strategic data selection process through active learning. This is particularly crucial in geophysics, where data collection can be both time-consuming and expensive. By focusing on reducing the number of data points needed for training without compromising model accuracy, our approach offers a significant improvement over traditional methods. Finally, we provide a comprehensive comparison of our machine learning models against the original numerical simulators, offering valuable insights into their efficiency and accuracy. This comparison not only highlights the potential of our models to replace expensive simulations but also sets a benchmark for future research in this domain.
\section{Methodology}
\begin{figure}[!htbp]
    \centering
    \includegraphics[width=0.5\linewidth]{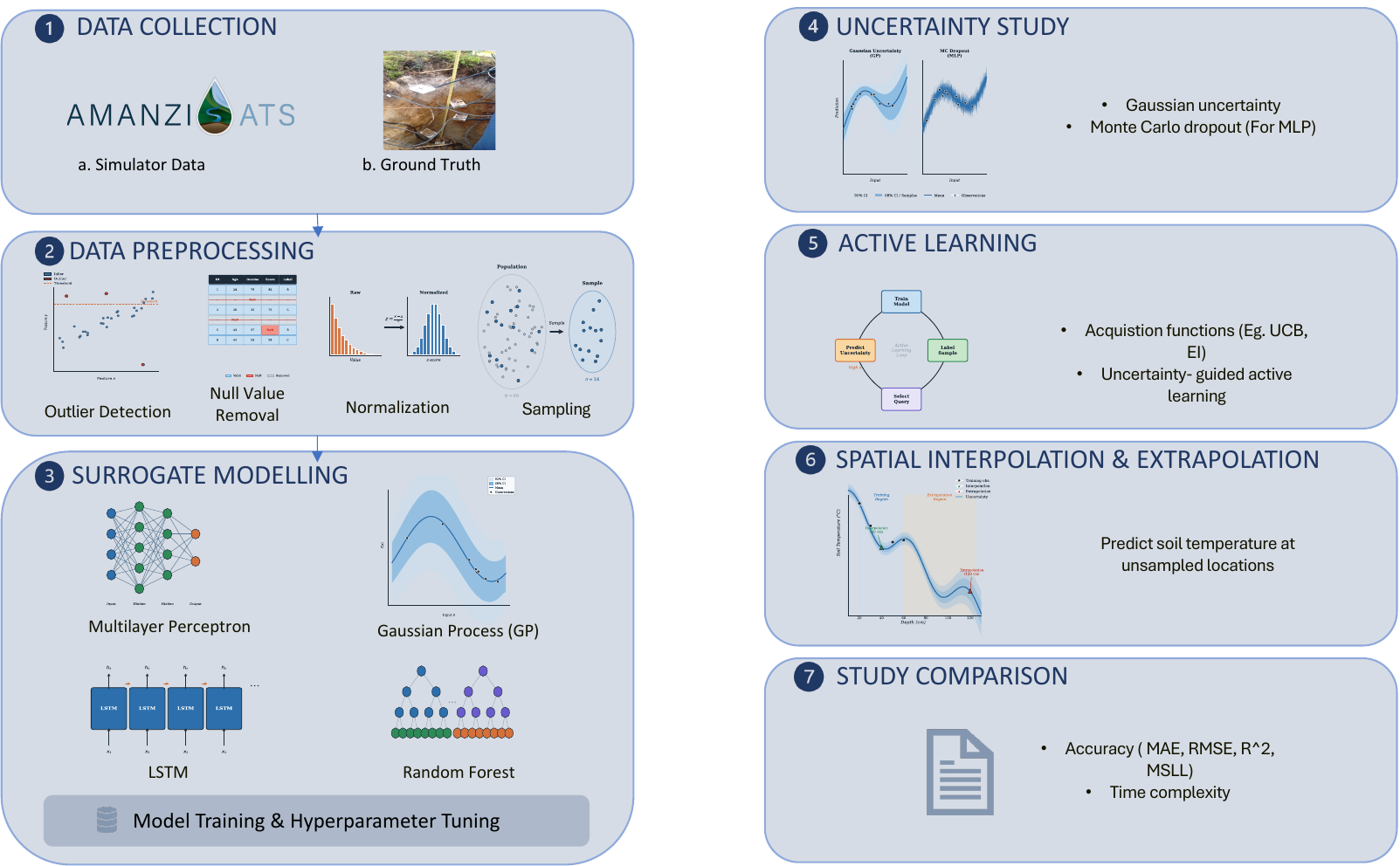}
    \caption{Surrogate Model Development, Evaluation, and Optimization.}
    \label{fig:Arch}
\end{figure}

As shown in Figure \ref{fig:Arch}, the workflow for surrogate model development, evaluation, and optimization is illustrated. 

\subsection{Data Collection and Preprocessing}
\begin{figure}[!htbp]
    \centering
    \includegraphics[width=0.5\linewidth]{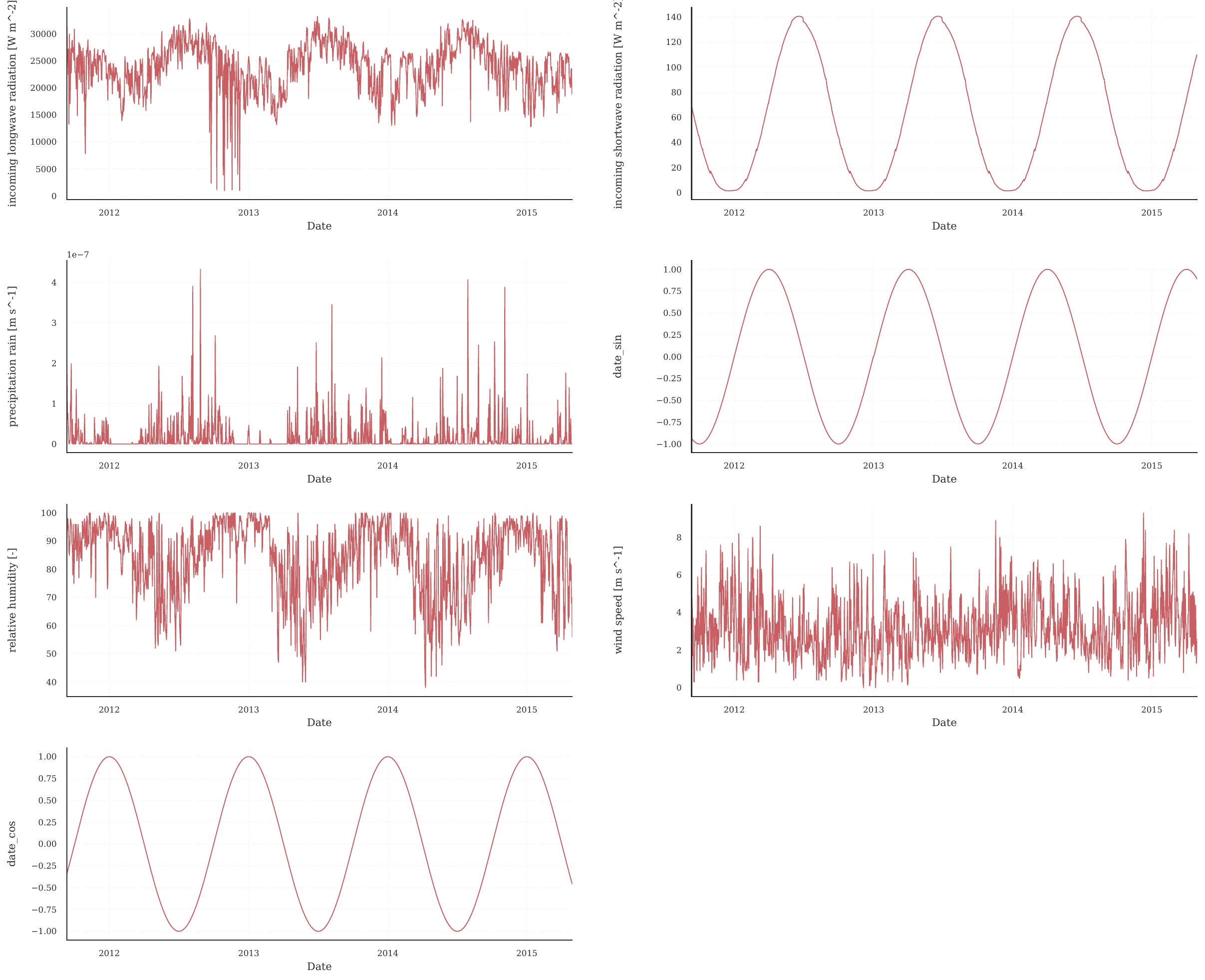}
    \caption{Input data variables across time.}
    \label{fig:enter-label}
\end{figure}

Our primary objective is to develop and evaluate machine learning surrogate models for geophysical simulations. These models are important for approximating complex simulation outcomes. To achieve this, we have compiled a comprehensive dataset aimed at facilitating the training and testing of these models, thereby enhancing the computational efficiency of our research. This simulator provides invaluable insights into various environmental settings and input variables. The dataset comprises a diverse array of input features critical to geophysical simulations, including:
\begin{itemize}
    \item Time [s]:  Captures temporal changes.
    \item Air Temperature [$^\circ$C]: Influences various geophysical processes.
    \item Incoming Longwave Radiation [W/m$^2$]: Energy from longwave radiation that impacts the environment.
    \item Incoming Shortwave Radiation [W/m$^2$]: Energy from this influencing surface processes.
    \item Precipitation Rain [mm/24h]: Water input into the system over a 24-hour period.
    \item Precipitation Snow [mm/24h]: Snowfall input into the system over a 24-hour period.
    \item Relative Humidity: Moisture content in the atmosphere.
    \item Wind Speed [m/s]: Affects heat and moisture carrier.
\end{itemize}
It is important to consider the temporal dimension to fully understand how environmental conditions change and how they affect geophysical processes. The data we are working with includes information about both spatial and temporal, covering various depths within the geophysical system, from 5 to 200 centimeters. Including spatial dimensions is crucial for capturing the vertical variations in environmental conditions, which play a significant role in geophysical simulations. Figure \ref{fig:enter-label} represents the input data variables across time.
\subsection{Feature Selection and Sensitivity Analysis}
In this study, all seven meteorological input parameters were used simultaneously to predict soil temperature across various depths. To better capture seasonal effects and temporal variability, the original date feature was transformed into three components: day\_of\_year (numerical representation of the day in the year), date\_sin, and date\_cos (cyclical encoding of the day of the year), providing a smooth representation of periodicity over time. This results in a total of 10 features.
To assess the relative importance of each input parameter, we conducted a local sensitivity analysis \cite{sensitivity2019variable} on the trained Gaussian process models. Our approach involved measuring how the model's predictions change when each input feature is adjusted by a small delta value of 0.1. We quantified the importance of each feature by calculating the mean absolute difference between the perturbed predictions and the original predictions. This method evaluates the sensitivity of the model's output to small changes in each input variable, while keeping all other variables constant. It provides valuable insight into which features most significantly influence soil temperature predictions.

\begin{figure}[!htbp]
    \centering
    \includegraphics[width=0.5\linewidth]{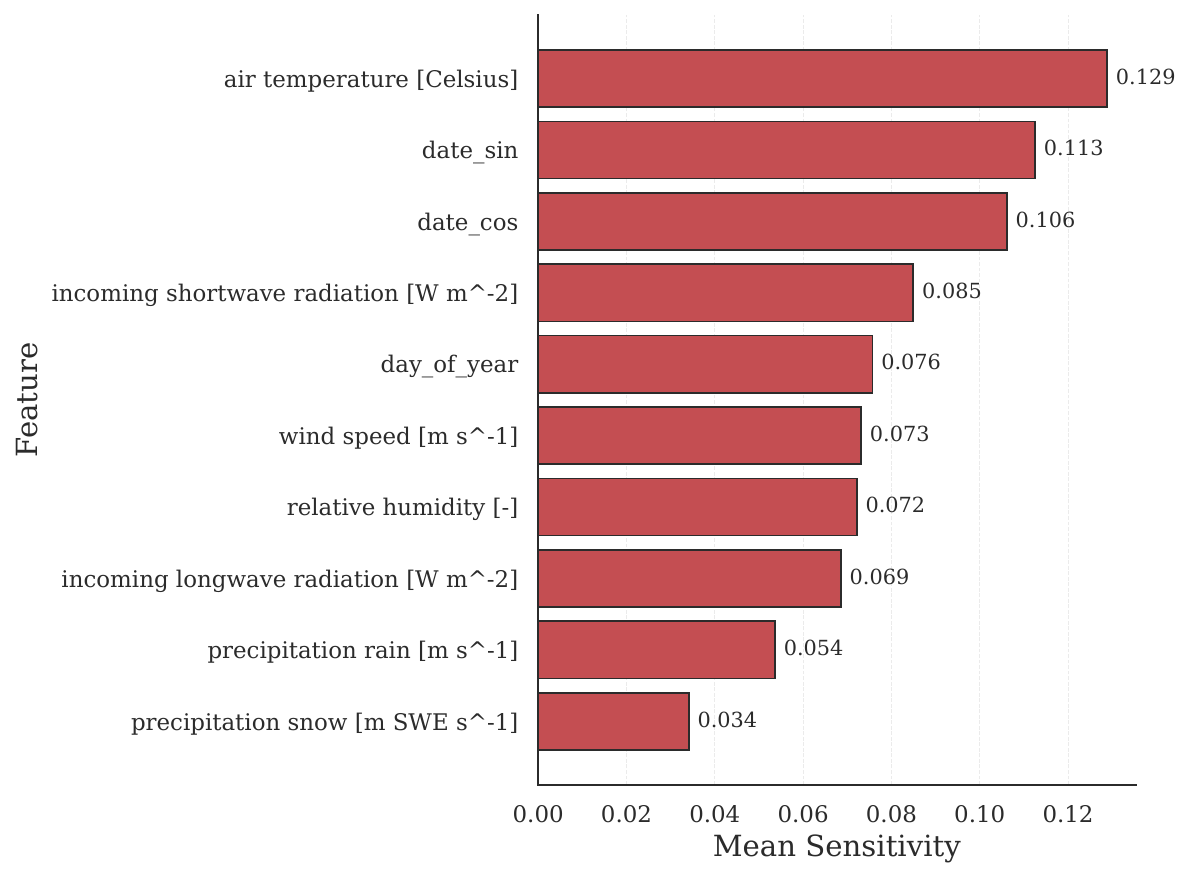}
    \caption{Feature importance of input parameters across different soil depths.}
    \label{fig:featureimportance}
\end{figure}

\begin{figure}[!htbp]
    \centering
    \includegraphics[width=0.5 \linewidth]{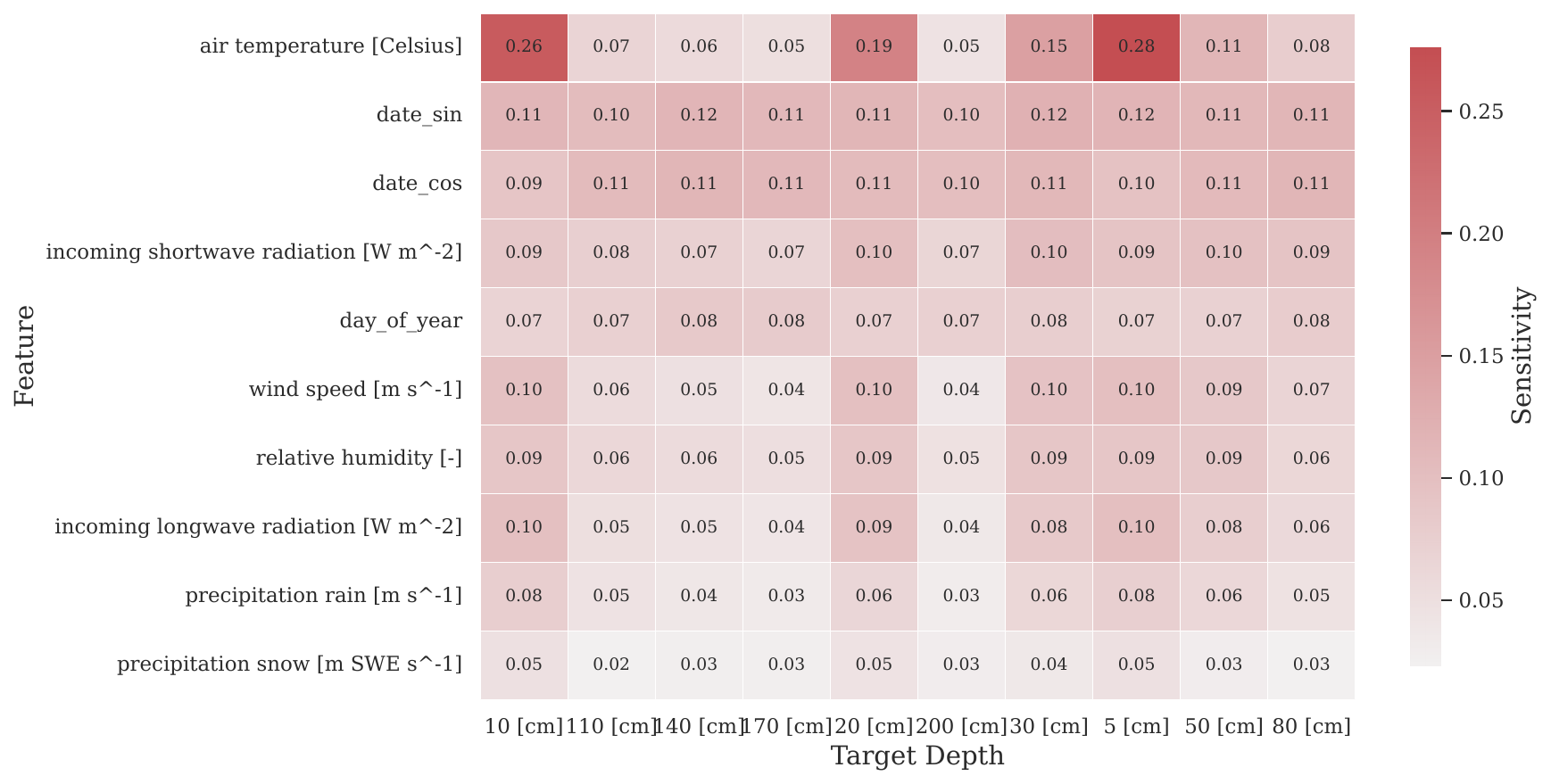}
    \caption{Heatmap of feature importance across soil depths.}
    \label{fig:featuireheatmap}
\end{figure}

After training the Gaussian Process model with all inputs combined, our sensitivity analysis revealed a clear hierarchy of feature importance across all soil depths represented in Figure \ref{fig:featureimportance}. Air temperature demonstrated the highest mean sensitivity (0.129), indicating its dominant influence on subsurface soil temperature predictions. The cyclical date encodings (date\_sin and date\_cos) ranked second and third with sensitivities of 0.113 and 0.106 respectively, highlighting the strong seasonal patterns in soil temperature dynamics. Incoming shortwave radiation (0.085) and day\_of\_year (0.076) showed moderate influence, while wind speed (0.073) and relative humidity (0.072) had similar but slightly lower impacts. Conversely, features such as incoming longwave radiation (0.069), precipitation rain (0.054), and precipitation snow (0.034) exhibited the lowest sensitivities, suggesting a more subtle role in the modeled outcomes.
Figure \ref{fig:featuireheatmap} provides a more granular view of feature importance across individual soil depths. Interestingly, air temperature exhibits particularly strong influence at shallow (5 cm, 0.28) and intermediate depths (170 cm, 0.19), while showing relatively lower sensitivity at other depths. This non-monotonic pattern suggests complex heat transfer mechanisms within the soil profile. The seasonal indicators (date\_sin and date\_cos) demonstrate remarkably consistent importance (approximately 0.11) across all depths, reinforcing the fundamental role of seasonal cycles in soil temperature regardless of depth. Incoming shortwave radiation shows slightly higher importance at middle depths (20 cm and 30 cm, both 0.10), which could reflect the balance between surface heat absorption and downward conduction processes.
\subsubsection{Handling Missing Values and Outlier Detection}
It is crucial to conduct effective data preprocessing in time series analysis, as it dramatically impacts the quality and performance of models. The choice of preprocessing methods depends on the characteristics of the time series data and the specific analysis goals. Selecting the best imputation method for handling missing values in time series data depends on the nature of the data and the extent of the missing data. Various imputation methods were considered, such as forward fill, backwards fill, and mean or median imputation \cite{azur2011multiple}. Following model creation and testing, it was found that the forward fill imputation method was the most effective. Detecting outliers is a crucial step in the data analysis process. This step revealed no significant outliers in the time series data, which suggests that the data was relatively clean and free from extreme values or errors. This simplifies the data preprocessing process and indicates a high level of data quality. To determine whether all seven parameters are necessary, we conducted additional experiments with reduced feature sets. Our findings showed that different depth ranges exhibited varying sensitivity to feature reduction. Specifically, shallow depths (5-30 cm) were less affected by the reduction, while middle and deeper soil layers showed greater dependency on the complete set of  inputs. This suggests that predicting temperature in deeper soil layers benefits more from having all initial inputs. 
\subsubsection{Normalisation and Scaling}
Two primary scaling techniques were used: standardization and min-max scaling \cite{han2011data}. Standardization adjusts the data to have an average of 0 and a standard deviation of 1. This is suitable for data that follows a Gaussian distribution. It ensures that variables with different units and variances are treated equally. On the other hand, min-max scaling confines the data to a specific range, typically between 0 and 1, making it useful for features with varying scales \cite{m__i__jordovicpavlovic_2022}. Other scaling methods considered were MaxAbs scaling, which sets the maximum absolute value of each feature to 1, and Robust scaling, which is resilient to outliers. After a thorough evaluation, standardization (Z-score scaling) was found to be the most effective method for our time series surrogate modelling.
\subsubsection{Sampling Techniques}
It is important to keep the chronological order of time series data in mind when evaluating a model's ability to predict future outcomes. We considered different sampling techniques, such as random splitting, Latin Hypercube Sampling (LHS) \cite{van_huong_le__2024}, and sequential splitting \cite{diego_botache__2023}. Random splitting led to poor outcomes because it couldn't effectively forecast past and future data points. Although LHS was good for creating diverse training sets, it struggled to preserve the time order in time series data. Ultimately, we found that sequential splitting worked best, allocating 80\% of the data for training and 20\% for testing. This approach preserves the time order, which is crucial for evaluating a model's forecasting capabilities and producing reliable results.
\subsection{Model Generation and Training}
In this section, we will outline the methodology employed for the model selection, training, hyperparameter tuning, and sampling methods in our study. Our primary focus will be on Gaussian processes and multi-layer perceptron models, with random forest and long short-term memory networks being used as comparison models. We will begin with a detailed discussion of the Gaussian process model.
\subsubsection{Gaussian Processe Model}
In this study, we are using Gaussian processes \cite{rasmussen2006gaussian} as one of our primary model because of their non-parametric nature and their ability to provide predictions and uncertainty estimates. The methodology involves several key steps: data preprocessing, model training, hyperparameter tuning using GridSearchCV \cite{achmad_baroqah_pohan__2024}, prediction, and evaluation. In the following sections, we will provide a detailed explanation of each step, with a focus on the mathematical foundations and the reasoning behind our choices.
Before training the model, the data undergoes standardization. Standardization transforms the features to have a mean of zero and a standard deviation of one. This process is essential for models like GP that are sensitive to the scales of input features. Mathematically, for each feature \( x \) in the training set \( X \):

\begin{equation}
x' = \frac{x - \mu}{\sigma},
\label{eq:standardization}
\end{equation}
where \( \mu \) and \( \sigma \) are the mean and standard deviation of the feature \( x \) in the training data. The same transformation is applied to the test data using the parameters \( \mu \) and \( \sigma \) computed from the training data.
For example, after applying standardization (Equation \ref{eq:standardization}), the feature \( x \) is transformed to \( x' \), ensuring that all features have a consistent scale across the dataset.

A Gaussian process is a collection of random functions, where any finite number of them have a joint Gaussian distribution. Unlike traditional methods that impose rigid assumptions on the data, GPs take a non-parametric approach, making them adapt to capturing complex and non-linear relationships inherent in geophysical phenomena. Furthermore, GPs excel at quantifying uncertainty by not only predicting the value at a new data point, but also estimating the associated prediction error, which is crucial when dealing with the inherent variability of subsurface properties in geophysics. Perhaps the greatest strength of GPs lies in their data-driven nature. By learning from existing simulation data, they can capture the specific characteristics and relationships relevant to the geophysical problem at hand, leading to more accurate surrogate models compared to generic function fitting approaches. It is completely specified by its mean function $\mu(\mathbf{x})$ and covariance function (kernel) $k(\mathbf{x}, \mathbf{x}')$: 

\begin{equation} f(\mathbf{x}) \sim \mathcal{GP}(\mu(\mathbf{x}), k(\mathbf{x}, \mathbf{x}')) 
 ,\end{equation}

\begin{figure}[!htbp]
    \centering
    \includegraphics[width=0.5\linewidth]{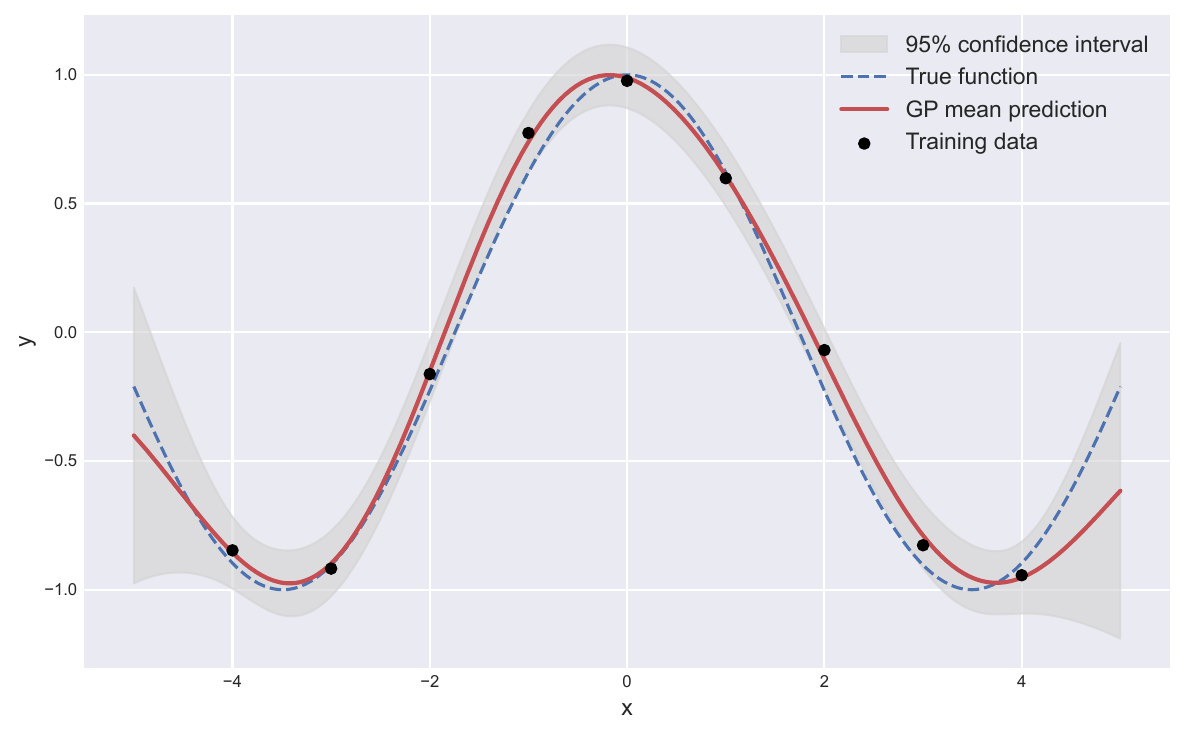}
    \caption{Gaussian Process Regression Using a Custom Exponential Squared Kernel.}
    \label{fig:figGPexample}
\end{figure}

In this example, Figure \ref{fig:figGPexample} illustrates Gaussian process regression using a custom kernel function in the context of machine learning and probabilistic modelling. It starts by defining a true function \( f(x) = \cos(0.9x) \) and then samples noisy training points \( (X, y) \). The kernel function, which is defined as an exponential squared kernel with parameters \( l \) and \( \sigma \), is used to compute the covariance matrix \( K \) between the training points. By employing Cholesky decomposition, it calculates the lower triangular matrix \( L \) such that \( K = LL^\top + sI \), where \( s \) represents the noise variance and \( I \) denotes the identity matrix. Subsequently, it uses the kernel function and the training data to predict the mean \( \mu \) and variance \( s \) at the test points \( X_{\text{test}} \), thus providing a Bayesian approach to regression with uncertainty estimates. The results are then visualized using Plotly, displaying the training data, the true function, the GP mean prediction, and a 95\% confidence interval around the prediction.
The choice of kernel significantly impacts the performance of the GP model. We experimented with various kernels \cite{machine_learning_application_of_generalized_gaussian_radial_basis_function_and_its_reproducing_kernel_theory_2024}, including the radial basis function (RBF) kernel, composite kernels, and the Matern kernel \cite{sergei_manzhos__2024}. The Matern kernel provided the best results, likely due to its flexibility in modeling functions that are not necessarily smooth. The Matern kernel is given by: 
\begin{equation} k_{\nu}(\mathbf{x}, \mathbf{x}') = \frac{2^{1-\nu}}{\Gamma(\nu)} \left( \sqrt{2\nu} \frac{\|\mathbf{x} - \mathbf{x}'\|}{\ell} \right)^{\nu} K_{\nu} \left( \sqrt{2\nu} \frac{\|\mathbf{x} - \mathbf{x}'\|}{\ell} \right) ,
\end{equation}
where $\nu$ controls the smoothness of the function, $\ell$ is the length scale, $\Gamma$ is the gamma function, and $K_{\nu}$ is the modified Bessel function \cite{zhen_hang_yang__2024} of the second kind. The noise term $\alpha$, set to 0.1 in this study, accounts for observation noise. This parameter helps prevent overfitting by regularizing the model.

Hyperparameter tuning is performed using grid search with cross-validation. GridSearchCV exhaustively searches over a specified parameter grid to find the best combination of hyperparameters based on the cross-validation performance. The key hyperparameters for the Matern kernel are:

\begin{itemize}
    \item \textbf{Length Scale (\( \ell \))}: Determines the distance over which points are correlated. Grid search values: [0.1, 1.0].
    \item \textbf{Smoothness Parameter (\( \nu \))}: Controls the smoothness of the function. Grid search values: [0.5, 1.5].
\end{itemize}

The objective is to maximize the log marginal likelihood during the cross-validation process:

\begin{equation}
\begin{split}
\log p(\mathbf{y} \mid \mathbf{X}, \theta) = & -\frac{1}{2} \mathbf{y}^T (K(\mathbf{X}, \mathbf{X}) + \sigma^2 \mathbf{I})^{-1} \mathbf{y} \\
& - \frac{1}{2} \log \lvert K(\mathbf{X}, \mathbf{X}) + \sigma^2 \mathbf{I} \rvert - \frac{n}{2} \log 2\pi ,
\end{split} 
\end{equation}
where \( \theta = (\ell, \nu) \). GridSearchCV evaluates the model performance using a k-fold cross-validation approach (e.g., \( k = 3 \)). The dataset is divided into \( k \) folds, and the model is trained on \( k-1 \) folds and validated on the remaining fold. This process is repeated \( k \) times, each time with a different fold as the validation set. The hyperparameters that yield the best average performance across all folds are selected.

\subsubsection{Multi-Layer Perceptron}
The study uses the multi-layer perceptron \cite{zhang2023surrogate} with Monte Carlo dropout \cite{Gal2016} as a comparison model to assess its ability to capture non-linear relationships in data and provide uncertainty estimates. Similar to the Gaussian process, the data is standardized using a StandardScaler. The MLP architecture comprises three hidden layers with 50, 100, and 50 neurons, respectively, using the rectified linear unit (ReLU) activation function \cite{DBLP:journals/corr/abs-1803-08375}. Monte Carlo dropout is integrated into the model to estimate uncertainty. Dropout is applied during both training and prediction phases, where random neurons are temporarily removed to prevent co-adaptation of neurons and enhance model robustness. During training, stochastic gradient descent (SGD) with an adaptive learning rate schedule optimizes model parameters. Regularization is implemented using an L2 penalty (controlled by alpha =0.05), which helps to mitigate overfitting by penalizing large weights.

Hyperparameter tuning is essential for optimizing the Multi-layer perceptron model to make accurate predictions. In this study, we used GridSearchCV from scikit-learn to systematically explore various combinations of hyperparameters. This method ensures that the MLP Regressor model is carefully adjusted to achieve the best performance based on the dataset and task requirements. The parameter grid for GridSearchCV includes important hyperparameters such as `hidden\_layer\_sizes`, `activation`, `solver`, `alpha`, and `learning\_rate`. These parameters are chosen to determine the architecture and optimization strategy of the MLP model. For example, `hidden\_layer\_sizes` specifies the structure of the hidden layers, while `activation` defines the activation function used in these layers (e.g., 'relu' or 'tanh').

During the grid search process, the dataset is divided into training and validation sets for cross-validation, usually with a cv=3 configuration. This helps in the reliable evaluation of each parameter combination's performance across different data subsets. The model is trained on the training data for each fold, and performance metrics such as mean squared error or \( R^2 \) score are calculated on the validation set. After considering all combinations, GridSearchCV identifies the best set of hyperparameters (`best\_params\_`) that maximize the model's performance based on the chosen scoring metric. This systematic tuning approach not only enhances the MLP Regressor's predictive accuracy, but also improves its generalization ability by preventing overfitting.

In summary, by using GridSearchCV for hyperparameter tuning, this study ensures that the MLP model is optimized to provide reliable and accurate predictions, making it suitable for applications in geophysical simulations and other domains where precision is crucial.
\subsubsection{Comparison Models}
In this research, we compared GP and MLP models with different surrogate models to evaluate their performance in predicting geophysical simulations. The two primary models used for comparison are the Random forest regressor \cite{atmos11010066} and the long short-term memory network \cite{hochreiter1997long}. Each of these models offers distinct advantages and is evaluated based on their ability to accurately predict geophysical data.

\paragraph{Random Forest Regressor}
The Random forest regressor is an ensemble learning method that uses multiple decision trees to improve accuracy and control overfitting. During training, the algorithm builds multiple decision trees and then combines their predictions. Each tree is built using a random subset of the data and features, ensuring that each tree is slightly different. For regression tasks, the final prediction is obtained by averaging the predictions of all individual trees. To enhance the performance of the Random forest regressor, we use RandomizedSearchCV in sckitlearn for hyperparameter tuning. This method involves exploring a predefined range of hyperparameters through random sampling, which is both computationally efficient and effective in identifying optimal parameter settings.

The hyperparameter distribution includes the number of estimators, maximum tree depth, minimum samples required to split an internal node, and minimum samples required at a leaf node. These hyperparameters govern various aspects of the model's complexity and its ability to make accurate predictions based on the training data. During the randomized search process, we evaluate 100 different combinations of hyperparameters using cross-validation (cv=5). This methodically assesses the model's performance across different subsets of the training data to ensure a robust evaluation. The best model is chosen based on the negative mean squared error, a reliable metric for assessing the accuracy of regression models.

Once the best hyperparameter settings are identified, we retrain the Random Forest Regressor using these optimal parameters. This retraining ensures that the final model is based on the best configuration found during the tuning process. We then evaluate the performance of this tuned model using the same metrics as the initial model, including mean squared error (MSE), root mean squared error (RMSE), and R-squared score (R2).
\paragraph{Long Short-Term Memory Networks}
In our research, we utilize long short-term memory networks as a surrogate model to compare the accuracy of geophysical simulations. To prepare the data, we standardize the features using the standard scaler to ensure that all features contribute equally to the model training. Then, we reshape the standardized training and test datasets to fit the input requirements of the LSTM network. The LSTM model has three layers, each with 150 units, and includes Dropout layers to prevent overfitting by randomly setting a fraction of input units to zero during training. The final layers include dense layers with ten units each, designed to output predictions for the target variables. We compiled the model using the RMSprop optimizer, which worked well for Recurrent Neural Networks (RNNs) because of its adaptive learning rate capabilities and used the mean squared error loss function to measure performance during training.

The training process involves fitting the model to the reshaped training data for 100 epochs with a batch size of 32 and a validation split of 20\% to monitor the model's performance on unseen data. The training time is recorded to evaluate the computational efficiency of the LSTM model.
After training, the model's predictions on the test data are evaluated using the same metrics as other surrogate models.

\subsection{Predictive Uncertainty Estimation}
In our research, uncertainty quantification \cite{rasmussen2006gaussian} is essential for improving the understandability of machine learning models used for geophysical simulations. Estimating uncertainty not only gives us a better understanding of how reliable our predictions are but also helps in decision-making, especially in situations where accurate uncertainty ranges are important. Gaussian Process regression inherently provides uncertainty estimates through its predictive distributions, allowing us to directly visualize prediction intervals. This feature is used to comprehend the variation and confidence in model predictions across different scenarios.

For Multilayer perceptron model, we introduce uncertainty quantification using Monte Carlo dropout \cite{tal_zeevi__2024}. This technique involves conducting multiple forward passes with dropout enabled during testing, thereby generating an ensemble of predictions. By averaging these predictions and calculating their standard deviation, we can get both mean predictions and uncertainty estimates. This not only helps the model make better predictions, but also gives us a better understanding of the uncertainty in neural network predictions.

Furthermore, using Monte Carlo dropout for uncertainty quantification provides a basis for implementing active learning strategies. By pinpointing areas of high uncertainty in predictions, we can intentionally choose new data points for training, thus enhancing the model progressively. This active learning approach guarantees that the model prioritizes areas where extra data would be most valuable, leading to improved prediction accuracy and computational efficiency.

To summarize, we use Gaussian process regression for its built-in uncertainty estimates and improve MLP models with Monte Carlo dropout to measure prediction uncertainties. This not only makes our predictive models more reliable, but also helps in making informed decisions in geophysical simulations.

\subsection{Active Learning Strategies}
\begin{algorithm}[!htbp]
\caption{Active Learning Loop using Gaussian Process Surrogate Model}
\label{alg:active_learning_gp}
\begin{algorithmic}[1]
    \State \textbf{Train the surrogate model} (GP) on the labeled dataset:
    \[
    \mathcal{D}_L = \{(x_i, y_i)\}_{i=1}^N.
    \]
    \State \textbf{Compute the acquisition function} $a(x)$ for all unlabeled points $x \in \mathcal{D}_U = \{x_i\}_{i=N+1}^M$:
    \begin{itemize}
        \item For uncertainty sampling: $a(x) = \sigma(x)$, the model's predictive standard deviation.
        \item For other strategies: $a(x)$ can represent expected improvement or upper confidence bound.
    \end{itemize}
    \State \textbf{Select the most informative query point}:
    \[
    x_q = \arg \max_{x \in \mathcal{D}_U} a(x).
    \]
    \State \textbf{Label the selected point}: Obtain $y_q$ for $x_q$ and update the labeled dataset:
    \[
    \mathcal{D}_L \leftarrow \mathcal{D}_L \cup \{(x_q, y_q)\}.
    \]
    \State \textbf{Update the unlabeled pool}: Remove the selected point from the unlabeled set:
    \[
    \mathcal{D}_U \leftarrow \mathcal{D}_U \setminus \{x_q\}.
    \]
    \State \textbf{Repeat} steps 1–5 until a stopping criterion is met, e.g.,
    \[
    \text{MSE} \leq \epsilon \quad \text{or} \quad R^2 \geq \tau,
    \]
    where $\epsilon$ and $\tau$ are predefined thresholds.
\end{algorithmic}
\end{algorithm}

In this study, we employ active learning strategies to optimize the selection of data points used for training our machine learning surrogates. This approach is crucial in reducing the computational cost associated with simulating data while ensuring the model's performance remains robust. We explore two primary methods: using predictive uncertainty and acquisition functions. As summarised in Algorithm \ref{alg:active_learning_gp}, each iteration selects the most informative query point based on the acquisition function and updates the labeled dataset until a convergence criterion is met.

Active learning leveraging predictive uncertainty involves iteratively selecting data points where the model's predictions exhibit the highest uncertainty. The goal is to iteratively improve the model by focusing on areas where it is least confident, thereby enhancing the overall prediction accuracy.

Formally, let $\mathcal{D}_L = \{(x_i, y_i)\}_{i=1}^N$ be the initial labeled dataset and $\mathcal{D}_U = \{x_i\}_{i=N+1}^M$ the unlabeled dataset. We train a Gaussian process model on $\mathcal{D}_L$, producing a predictive mean $\mu(x)$ and standard deviation $\sigma(x)$ for each point in $\mathcal{D}_U$.



Mathematically, the stopping criterion can be defined based on the mean squared error or R-squared ($R^2$) value. The iterative process continues until $\text{MSE} \leq \epsilon$ or $R^2 \geq \tau$, where $\epsilon$ and $\tau$ are predefined thresholds.

\subsubsection{Using Acquisition Functions}

Acquisition functions are another pivotal tool in active learning, guiding the search for the next optimal sampling point by balancing exploration and exploitation. Here, we focus on two common acquisition functions: Upper Confidence Bound (UCB) and Expected Improvement (EI).

\paragraph{Upper Confidence Bound:}

The UCB acquisition function aims to maximize the upper bound of the confidence interval, balancing the mean prediction and uncertainty. It is defined as:

\begin{equation}
a_{\text{UCB}}(x; \lambda) = \mu(x) + \lambda \sigma(x),
\end{equation}
where $\lambda$ is a parameter that controls the trade-off between exploration (high $\lambda$) and exploitation (low $\lambda$). The next query point $x_q$ is selected as:

\begin{equation}
x_q = \arg \max_{x \in \mathcal{D}_U} a_{\text{UCB}}(x; \lambda),
\end{equation}

\paragraph{Expected Improvement:}

The EI acquisition function considers not only the probability of improvement but also the expected magnitude of improvement. It is given by:

\begin{equation}
\begin{aligned}
\text{EI}(x; \xi) &= (\mu(x) - f(x^*) - \xi) \Phi \left( \frac{\mu(x) - f(x^*) - \xi}{\sigma(x)} \right) \\
&\quad + \sigma(x) \phi \left( \frac{\mu(x) - f(x^*) - \xi}{\sigma(x)} \right),
\end{aligned}
\end{equation}
where $f(x^*)$ is the value of the best-known solution, $\Phi$ is the cumulative distribution function (CDF), and $\phi$ is the probability density function (PDF) of the standard normal distribution. The parameter $\xi$ controls the trade-off between exploration and exploitation. The next query point $x_q$ is selected as:

\begin{equation}
x_q = \arg \max_{x \in \mathcal{D}_U} \text{EI}(x; \xi).
\end{equation}

In both methods, after selecting and labeling the new data point, the GP model is retrained, and the process is repeated. This iterative approach ensures that the model focuses on the most informative points, thereby improving efficiency and accuracy with fewer labeled samples. By integrating these active learning strategies, we effectively reduce the number of required labeled data points, thus accelerating the training process. The combination of predictive uncertainty and acquisition functions provides a robust framework for improving model reliability and performance in geophysical simulations.

\subsection{Interpolation and Extrapolation of Spatial Data}
In this study, we use multi-layer perceptrons and gaussian process models to extrapolate or interpolate soil temperature profiles at different depths. Along with the existing data, we include temporal features like day of the year, cosine-transformed day of the year, and sine-transformed day of the year to capture seasonal variations. We prepare the data systematically for these models to facilitate spatial interpolation and extrapolation. In the interpolation setup, we exclude a single depth (e.g., 10 cm) from the training set and train the model on all remaining depths (e.g., 5 cm, 20 cm, ..., 200 cm). This mimics the real-world scenario where temperature measurements are missing at certain intermediate depths. We train the models using the standardized features and predict temperatures at the excluded (test) depth. The model performance is evaluated using metrics such as RMSE, $R^2$, and mean standardized log loss (MSLL), with the latter quantifying the model’s deviation from a naive baseline prediction.

The extrapolation setup is specifically designed to predict temperatures at depths that fall outside the range of the training data, rather than merely reserving a single depth for interpolation. For each target depth, we set up a custom set of training depths that either precede or follow it, based on its position in the profile. For instance, when predicting the temperature at a depth of 200 cm, the model is trained exclusively on data from depths ranging from 5 cm to 170 cm and does not have access to measurements at or beyond the test depth. This approach simulates situations where sensor measurements are unavailable beyond a certain range, necessitating the model to extrapolate the learned trends. 

To ensure our model is trained consistently, we standardize the input features using StandardScaler. This step is crucial because it normalizes the feature values across different depths, allowing the models to learn effectively from the data and generalize to new situations. By incorporating spatial and temporal information, we enhance the predictive capability of these models. Adding depth as a feature helps the model capture soil temperature variations at different depths, which is essential for accurate temperature prediction. By encoding seasonal patterns using cosine and sine transformations of the day of the year, the model can better understand seasonal temperature changes, improving prediction accuracy over time. Through systematic data preparation with spatial and temporal dimensions, this study aims to provide reliable insights for geophysical simulations and environmental monitoring applications, where accurate soil temperature predictions are crucial.

\section{Experimental Results}
\subsection{Benchmark Mathematical Functions}
In machine learning and surrogate modeling, it's crucial to develop and validate models to ensure they work effectively and efficiently. This is especially important when these models are used in complex simulations, such as those in geophysical research. The first step in this development process involves experimenting and evaluating models to make sure they are strong and can accurately represent the intricate dynamics of the systems they aim to simulate. In this stage, toy datasets that are created by mathematical fuctions used as simplified versions of real-world problems. These simplified datasets assist in the early development, calibration, and validation of machine learning-based models before they are applied in more complex and computationally intensive real geophysical simulations.

This study focuses on two well-known mathematical functions: the Branin function \cite{charles_f__jekel__2021} and the Friedman function \cite{marcos_duarte_maia__2002}. Both of these functions are complex and display linear and non-linear behaviour, which makes them ideal for evaluating and improving surrogate modeling techniques. The Branin function is a well-established two-dimensional optimization problem known for its non-linear characteristics and multiple local minima. These features make it an excellent candidate for testing the performance of surrogate models. Successfully modeling the Branin function provides a foundation for addressing real-world optimization problems with similar complexities.

The mathematical formulation of the Branin function is as follows:
\begin{equation}
\begin{aligned}
\text{Branin}(x_1, x_2) &= a \left(x_2 - b x_1^2 + c x_1 - r\right)^2 \\
&\quad + s (1 - t) \cos(x_1) + s + 5x_1,
\end{aligned}
\end{equation}
where \(a = 1\), \(b = \frac{5.1}{4\pi^2}\), \(c = \frac{5}{\pi}\), \(r = 6\), \(s = 10\), and \(t = \frac{1}{8\pi}\). The Friedman function, introduced by Friedman in 1991, is a multivariate function renowned for its complexity. It has been extensively used as a benchmark in regression and machine learning. The function involves multiple input variables, making it suitable for evaluating the adaptability and robustness of surrogate modeling techniques. The mathematical formulation of the Friedman function is given by:
\begin{equation}
\begin{aligned}
\text{Friedman}(x_1, x_2, x_3, x_4, x_5) &= 10 \sin(\pi x_1 x_2) + 20 (x_3 - 0.5)^2 \\
&\quad + 10 x_4 + 5 x_5 .
\end{aligned}
\end{equation}

In this study, we used the Branin and Friedman functions as benchmarks to develop and validate Multilayer perceptron and Gaussian process models. The experiments also involved active learning strategies, which utilized acquisition functions and predictive uncertainty to improve model performance and reliability. The MLP and GP models were trained on synthetic datasets generated from the Branin and Friedman functions. These models were refined iteratively through active learning, where acquisition functions were used to select the most informative data points for model training. This method aimed to maximize model accuracy while minimizing computational effort.

\subsubsection{Gaussian Process and MLP Modelling Using Mathematical Functions}
The results from modelling the Branin and Friedman functions using Gaussian process and Multilayer perceptron models reveal insightful differences in their performance, providing a robust foundation for selecting the appropriate surrogate modelling technique for complex simulations. The results from modelling the Branin and Friedman functions using GP and MLP models are summarized in Tables \ref{tab:branin_comparison} and \ref{tab:friedman_comparison}.
\begin{table}[!htbp]
\caption{Branin Function comparison for MLP and GP models}
\centering
\begin{tabular}{lllll}
\toprule
Model & RMSE & MSE & R-squared & MSLL \\
\midrule
GP  & 0.004 & 0.002 & 1.000 & -0.002 \\
MLP & 0.337 & 0.113 & 0.999 & -0.001 \\
\bottomrule
\end{tabular}
\label{tab:branin_comparison}
\end{table}
For the Branin function, the Gaussian process model achieved superior performance across all evaluation metrics compared to the MLP model. The GP model attained an RMSE of 0.004 and an MSE of 0.002, indicating highly accurate predictions with minimal error. The R\(^2\) score of 1.000 further emphasizes the model's perfect fit to the data, which is corroborated by a low MSLL of -0.002, signifying that the GP model's predictive uncertainty is well-calibrated and the predictions are reliable. On the other hand, the MLP model exhibited higher error rates, with an RMSE of 0.337 and an MSE of 0.113. Although the MLP model's R\(^2\) score of 0.999 is still remarkably high, suggesting a very good fit, it is slightly lower than that of the GP model. The MSLL of -0.001 for the MLP model, though relatively close to that of the GP model, indicates that the MLP's predictive uncertainty is not as well-calibrated.
\begin{table}[!htbp]
\caption{Friedman Function comparison for MLP and GP models}
\centering
\begin{tabular}{lllll}
\toprule
Model & RMSE & MSE & R-squared & MSLL \\
\midrule
GP  & 0.254 & 0.064 & 0.997 & -0.002 \\
MLP & 0.494 & 0.244 & 0.990 & -0.002 \\
\bottomrule
\end{tabular}
\label{tab:friedman_comparison}
\end{table}
When evaluating the models on the Friedman function, a similar trend is observed. The GP model outperformed the MLP model with an RMSE of 0.254 and an MSE of 0.064, compared to the MLP's RMSE of 0.494 and MSE of 0.244. The R\(^2\) score of 0.997 for the GP model suggests an excellent fit to the data, whereas the MLP model's R\(^2\) score of 0.990, while still high, indicates a slightly less accurate fit. Both models exhibited similar MSLL values of -0.002, implying comparable performance in terms of predictive uncertainty. Across both the Branin and Friedman functions, GP models consistently outperformed MLP models in terms of RMSE, MSE, and R\(^2\) scores. This suggests that GP models are more effective at capturing the underlying complexities of these benchmark functions, likely due to their ability to provide uncertainty estimates and adaptively adjust their predictions based on the data. Also, The MSLL values for both GP and MLP models were low, indicating well-calibrated predictive uncertainties. However, the GP models demonstrated slightly better calibration, as evidenced by their lower MSLL values. This highlights the advantage of using GP models in scenarios where understanding the uncertainty of predictions is crucial.

\subsubsection{Predictive Uncertainty on Benchmark Mathematical Functions}
This study evaluated the accuracy of a Gaussian Process model in predicting the outcomes of two benchmark mathematical functions, specifically the Branin and Friedman functions. The primary objective was to analyze the predictive uncertainty of the model and gain insights into its reliability. Understanding predictive uncertainty is crucial for decision-making, risk management, and resource allocation, as it allows individuals and organizations to make well-informed decisions, thus enhancing the robustness and reliability of their choices.

In analyzing the Branin function, a key aspect was examining the predictive uncertainty, which is represented by the standard deviation of the predictions. Predictive uncertainty addresses the question, "How confident is the model in its predictions?". Low uncertainty values suggest that most predictions are closely aligned with the average prediction, indicating high confidence in the model's ability to accurately predict the Branin function's output values. A narrow prediction range signifies that the model is performing well.

\begin{figure}[!htbp]
    \centering
    \includegraphics[width=0.5\linewidth]{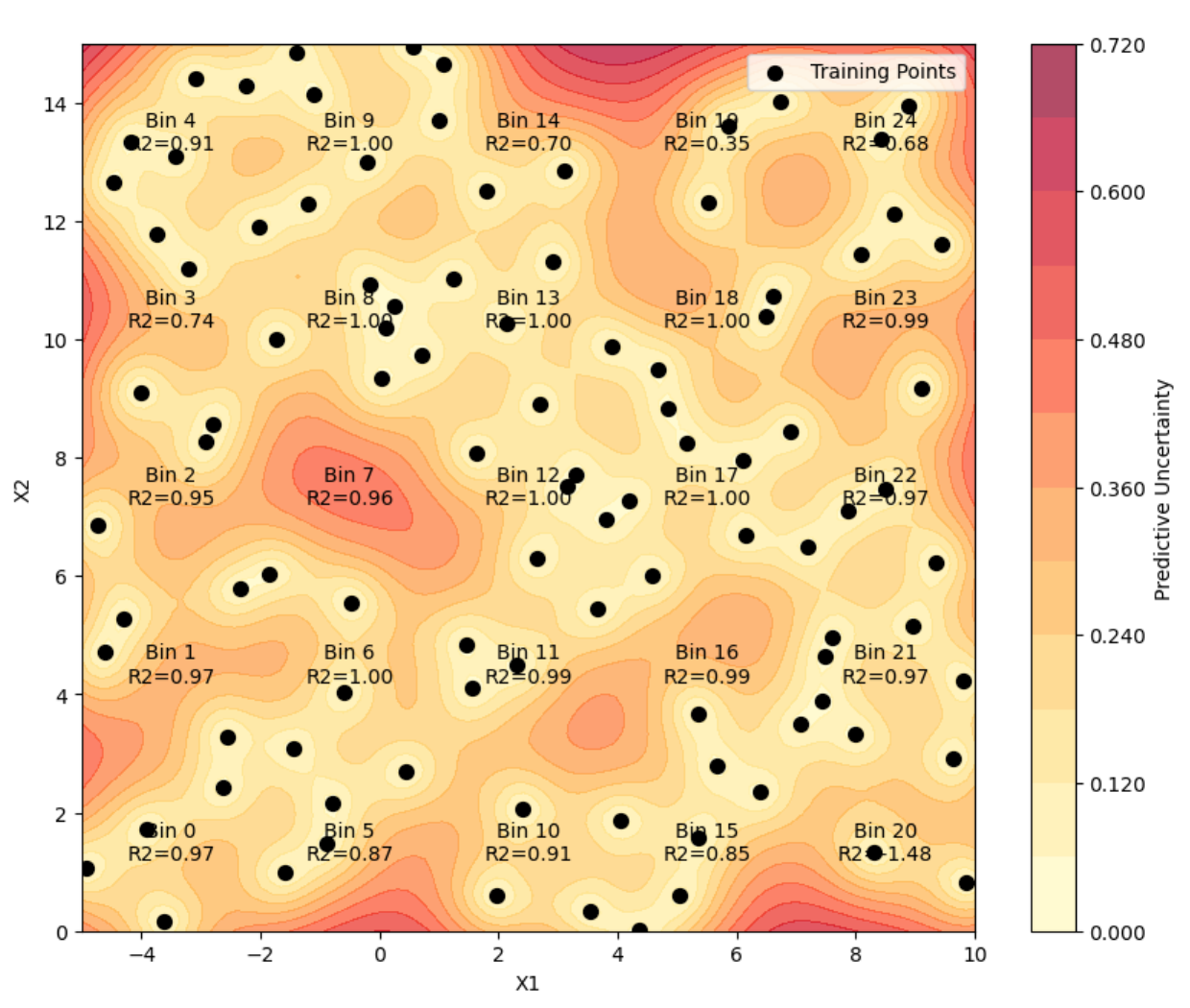}
    \caption{Uncertainty contour plot of GP along with bin R squared values.}
    \label{fig:contourplot}
\end{figure}

Figure \ref{fig:contourplot} represents the GP model's uncertainty contour plot along with grid R squared values. The grid is divided into boxes, with a fixed number of bins along the X1 and X2 dimensions. Each data point is assigned to a box based on its coordinates, and R squared values are calculated for each box to show how well the model predicts values in that region. The color map generates a predictive uncertainty contour plot, offering valuable insights into the GP model's confidence across the input space. Warmer colors on the plot indicate regions with higher uncertainty, which may be areas of interest for further exploration or data collection. Black markers represent training points obtained through Latin hypercube sampling, a strategic method for distributing training points across the input space. The placement of these points is crucial for model accuracy. The scatter plot shows the distribution of training points and highlights their spatial coverage. This visualization helps identify areas with low predictive uncertainty where the GP model is more confident in its predictions. Red markers indicate remaining points from the synthetic data, serving as visual indicators of the testing set. This analysis guides decision-making in experimental design by identifying regions of interest and understanding the model's predictive capabilities.

\begin{figure}[!htbp]
    \centering
    \includegraphics[width=\textwidth]{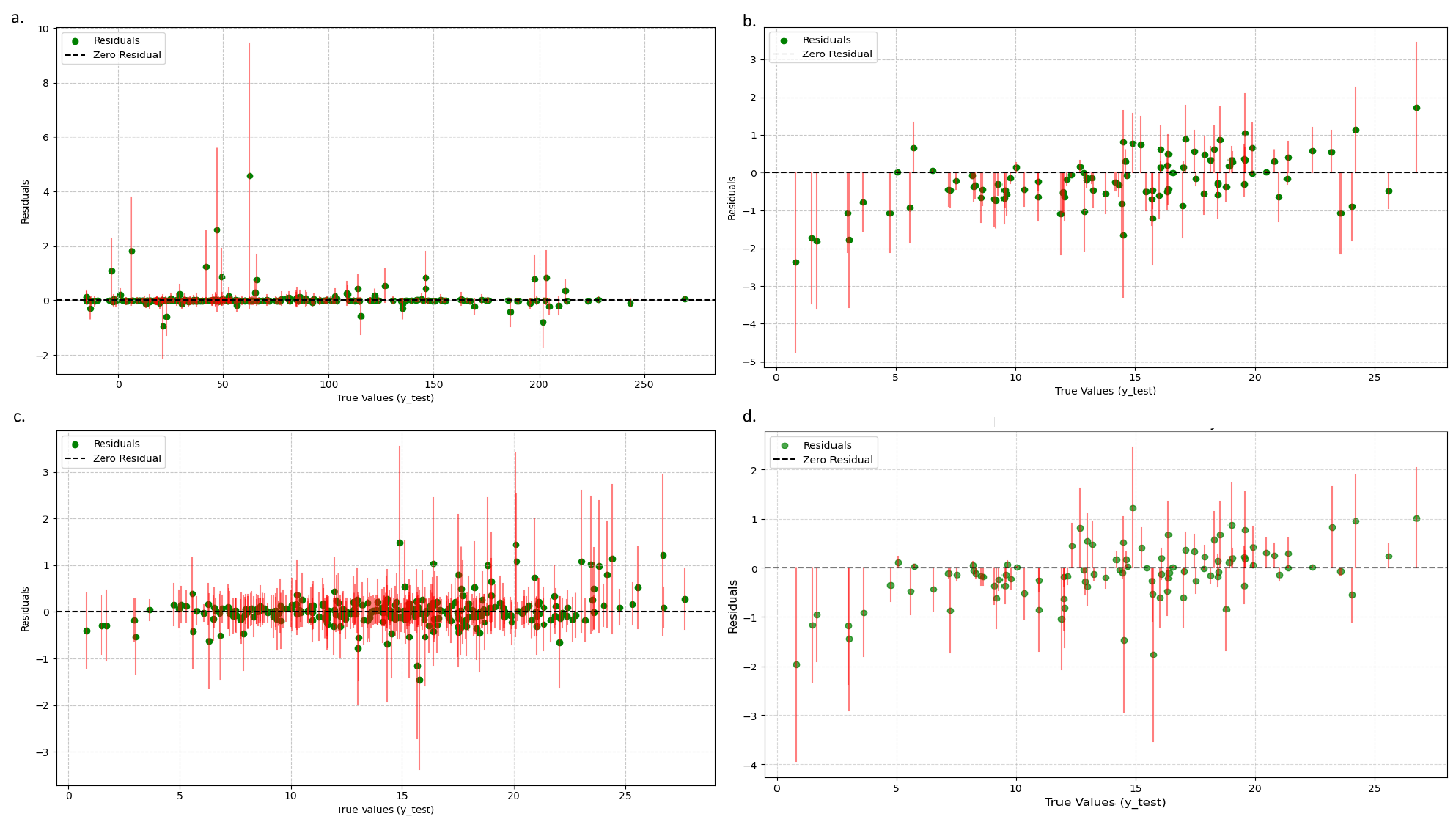}
    \caption{
    Residual error plots with uncertainty of predictions for:
    (a) Branin GP,
    (b) Branin MLP,
    (c) Friedman GP, and
    (d) Friedman MLP.
    }
    \label{fig:comparison}
\end{figure}

Figure \ref{fig:comparison} represents the residuals plots for the Branin and Friedman functions using Gaussian process and multilayer perceptron models. When analyzing the residuals plot for the Branin function using the GP model, it is observed that the residuals are generally close to zero, indicating accurate predictions. The red error bars, representing uncertainty estimates, vary in size, with larger uncertainties corresponding to higher residuals. This suggests that the GP model effectively captures the uncertainty in its predictions, particularly in areas where the model is less confident. However, some points exhibit relatively high residuals and large uncertainty, indicating areas where the model could potentially be improved.

Similarly, when examining the residuals plot for the Branin function using the MLP model, the trend shows residuals mostly clustered around zero. However, the uncertainty estimates appear to be more evenly distributed compared to the GP model. This implies that while the MLP model is generally accurate, it does not capture uncertainty variability as effectively as the GP model. There are instances of large residuals with moderate uncertainty, indicating that the MLP model occasionally makes significant prediction errors without consistently reflecting this in its uncertainty estimates.

Moving on to the Friedman function, the residuals plot for the GP model reveals residuals that are tightly clustered around zero, with small uncertainty estimates for most points. This indicates that the GP model provides highly accurate and confident predictions for the Friedman function. The few points with larger residuals also exhibit higher uncertainty, aligning with the model's ability to accurately capture its prediction confidence. Conversely, the residuals plot for the Friedman function using the MLP model shows residuals that are generally close to zero but with a wider spread compared to the GP model. The uncertainty estimates noticeably differ, with larger uncertainties for many points, suggesting that the MLP model is less confident in its predictions for the Friedman function. The comparison of the GP and MLP models for the Branin and Friedman functions clearly demonstrates that the GP model consistently shows tighter residuals and more accurate uncertainty estimates, indicating higher confidence in its predictions.

 On the other hand, the MLP model, while generally accurate, exhibits a wider spread of residuals and less consistent uncertainty estimates. These observations suggest that the GP model may be better suited for tasks requiring high prediction accuracy and reliable uncertainty quantification, whereas the MLP model may require additional refinement to achieve similar performance.

\subsubsection{Active Learning Using Predictive Uncertainty on Benchmark Mathematical Functions}
\begin{figure}[!htbp]
    \centering
    \includegraphics[width=1\linewidth]{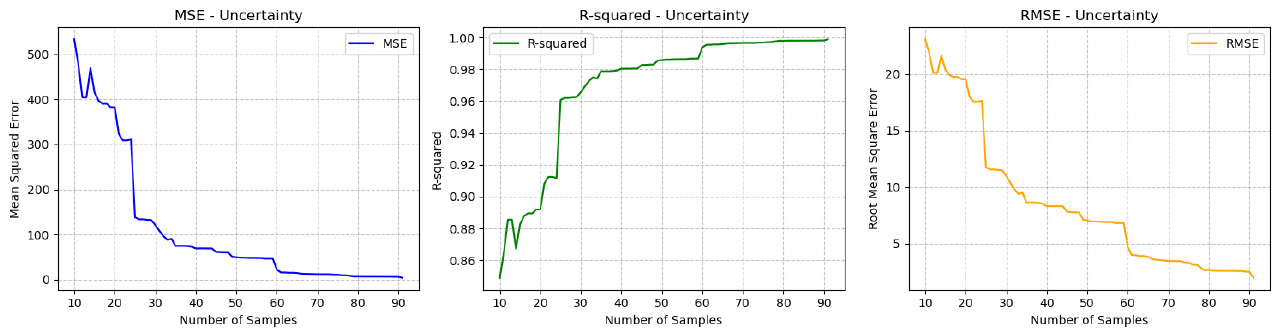}
    \caption{MSE, R-squared, RMSE values over time (using uncertainty).}
    \label{fig:acctiveuncer}
\end{figure}
Figure \ref{fig:acctiveuncer} illustrates the performance of the Gaussian process model using the uncertainty-based acquisition function. Initially, the MSE fluctuates but shows a consistent decline as more samples are added, stabilizing around 40 samples. This decline in MSE indicates that the model's predictions are becoming increasingly accurate with additional data points. The R-squared values start at approximately 0.86 and rise steadily, approaching near-perfect correlation (1.0) after around 30 samples. This steady increase demonstrates the model's improved predictive capability. Similarly, the RMSE decreases significantly, indicating a reduction in prediction error and further reinforcing the model's growing accuracy and confidence.
\subsubsection{Active Learning Using Acquisition Functions on Benchmark Mathematical Functions}

\begin{figure}[!htbp]
    \centering
    \includegraphics[width=1\linewidth]{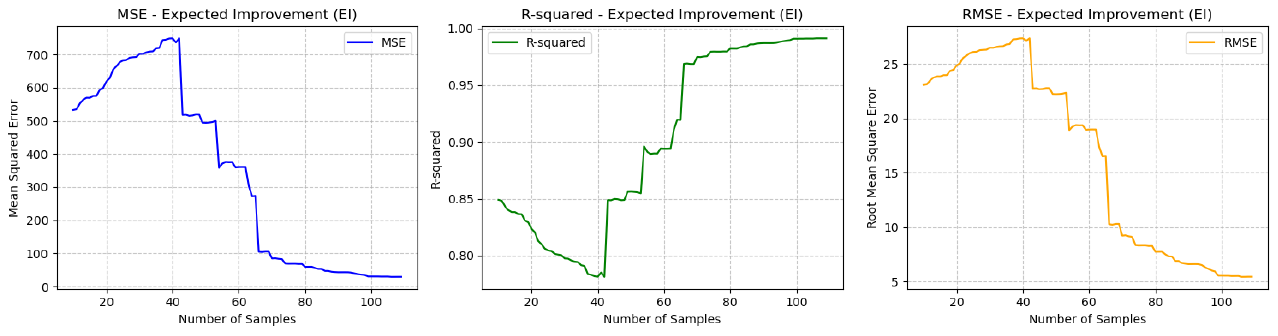}
    \caption{MSE, R-squared, RMSE values over time (using EI).}
    \label{fig:activeei}
\end{figure}
In Figure \ref{fig:activeei}, The graph shows the performance of the GP model using the EI-based acquisition function. The mean squared error first sharply increases and then dramatically drops after about 40 samples. This indicates that the EI method effectively identifies and samples from informative regions, leading to a significant improvement in model accuracy after a certain point. The R-squared values start lower compared to the uncertainty method, at around 0.8, but eventually achieve a near-perfect correlation after about 60 samples. The root mean squared error plot follows a similar trend to the MSE plot, with an initial rise followed by a steep decline, indicating that the model's predictive accuracy improves significantly with additional samples.
\begin{figure}[!htbp]
    \centering
    \includegraphics[width=1\linewidth]{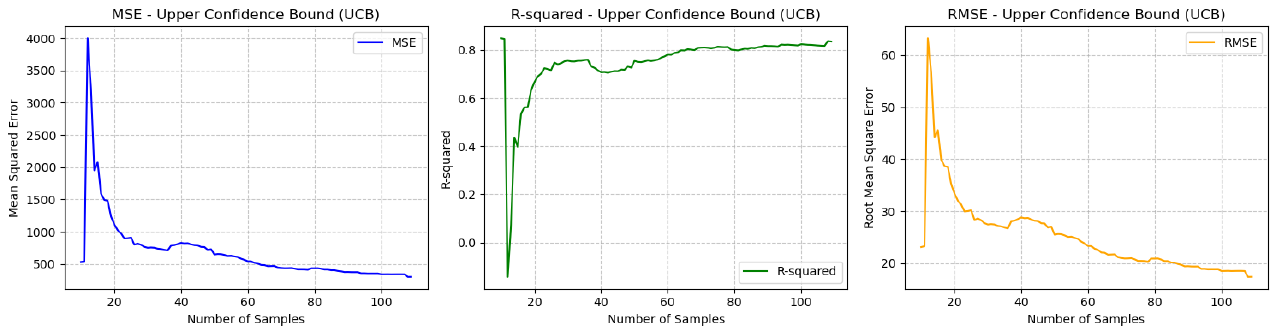}
    \caption{MSE, R-squared, RMSE values over time (using UCB).}
    \label{fig:activeucb}
\end{figure}
The UCB-based acquisition function's performance is shown in Figure \ref{fig:activeucb}. The MSE initially starts very high but decreases rapidly within the first 20 samples. This suggests that the UCB method quickly identifies and samples from high-uncertainty regions, thereby improving the model's accuracy early on. Although the decline in MSE is not as steep as in the EI approach, it shows a more consistent improvement over time. The R-squared values rise quickly and stabilize around 0.8, indicating a moderate but steady enhancement in predictive accuracy. The RMSE also declines rapidly initially and stabilizes at a lower value, reflecting consistent improvement in the model's performance.
\subsection{Evaluation of Model Performance on Temperature Observations}
The evaluation of model performance was conducted using observed data between different machine learning models. The models evaluated include Gaussian processes, multilayer perceptron, random forest, and long short-term memory networks. Key performance metrics such as root mean square error, mean squared error, R-squared, and mean standardized log loss were used to assess each model's predictive accuracy and uncertainty quantification. The results are summarized in Table \ref{tab:result1}.

\begin{table}[!htbp]
\caption{Surrogate Model comparison}
\centering
\begin{tabular}{lllll}
\toprule
Model & RMSE & MSE & R-squared & MSLL \\
\midrule
GP            & 0.963 & 0.928 & 0.963 & -0.277 \\
MLP           & 0.905 & 0.820 & 0.968 & -0.072 \\
Random Forest & 0.974 & 0.949 & 0.963 & -- \\
LSTM          & 1.053 & 1.053 & 0.960 & -- \\
\bottomrule
\end{tabular}
\label{tab:result1}
\end{table}

The GP model demonstrated a strong performance with an RMSE of 0.963, indicating a close match between predicted and actual values. The MSE value of 0.928 further corroborates the model's predictive accuracy. The R² score of 0.963 shows a high proportion of variance explained by the model, suggesting reliable predictions across the dataset. The negative MSLL value of -0.277 reflects a competent uncertainty quantification, with the GP model effectively capturing the variability in predictions. In comparison, the MLP model achieved slightly better accuracy metrics with an RMSE of 0.905 and an MSE of 0.820. The R² score of 0.968 indicates a slightly better fit than the GP model. However, the MSLL value of -0.072 suggests that while the MLP model provides accurate predictions, it may not quantify uncertainty as effectively as the GP model.

The random forest model, with an RMSE of 0.974 and an MSE of 0.949, performed comparably to the GP model in terms of predictive accuracy, as reflected by an identical R² score of 0.963. The LSTM model exhibited the highest RMSE and MSE values at 1.053, with an R² score of 0.960. These metrics indicate that while the LSTM model captures a significant portion of the variance in the data, it is less accurate than the other models tested. 

Overall, the GP model emerges as the most balanced in terms of accuracy and uncertainty quantification. This makes it a reliable choice for soil temperature predictions, particularly when understanding the confidence in predictions is crucial. The comparative analysis underscores the importance of selecting appropriate models based on the specific requirements of accuracy and uncertainty quantification in geophysical simulations.

\subsection{Comparison with Simulator Results}
The comparison of computational efficiency reveals that surrogate models achieve significant performance gains over the original simulator. As shown in Table \ref{tab:timetable}, all machine learning surrogates demonstrate substantial speed improvements. The original simulator requires approximately 400 seconds to complete its preediction, while the fastest surrogate models can finish the entire pipeline in under 5 seconds. It is important to note that we are measuring the time complexity of the final optimized models only—excluding the time spent on the hyperparameter optimization process. This ensures a fair comparison of actual model deployment efficiency.
\begin{table}[!htbp]
\caption{Comparison of computational times (in seconds) between the ML surrogate models and simulator}
\centering
\begin{tabular}{llll}
\toprule
Model & Training & Prediction & Total Time \\
\midrule
GP            & 15.738 & 0.031 & 15.769 \\
MLP           & 4.563  & 0.005 & 4.568 \\
Random Forest & 11.634 & 0.007 & 11.641 \\
LSTM          & 4.550  & 0.001 & 4.551 \\
Simulator     & --     & --    & 400 \\
\bottomrule
\end{tabular}
\label{tab:timetable}
\end{table}
The MLP is the most computationally efficient surrogate, with a total execution time of 4.568 seconds (comprising 4.563 seconds for training and 0.005 seconds for prediction). This represents a 98.9\% reduction in computational time compared to the original simulator. The LSTM model shows similar efficiency, completing the task in 4.551 seconds, benefiting from its optimized prediction phase which takes only 0.001 seconds. 

The Random Forest model requires more moderate computational resources, taking a total of 11.641 seconds, while the Gaussian Process incurs the highest computational cost among the surrogates at 15.769 seconds due to its intensive preprocessing and training phases. Despite this, it still achieves a 96.1\% speedup compared to the original simulator. All experiments apart from simulator were performed on a MacBook Pro (Nov 2023) equipped with an Apple M3 Max chip, 36 GB of unified memory, and running macOS Sequoia 15.5.

The project focuses on developing machine learning models to replace time-consuming numerical simulations in geophysics. These models aim to predict soil temperature at different depths, providing faster and scalable alternatives to traditional methods. The study assesses the accuracy and reliability of these models by comparing them to simulator outputs using metrics like RMSE, MSE, and R-squared. The comparison demonstrates the potential of machine learning models to improve the efficiency and accuracy of geophysical predictions, which can lead to significant advancements in computational geosciences.
\begin{table}[!htbp]
\caption{Comparison Between Surrogate Models and Simulator Output}
\centering
\begin{tabular}{llll}
\toprule
Model & RMSE & MSE & R-Squared \\
\midrule
GP            & 0.963 & 0.928 & 0.963 \\
MLP           & 0.905 & 0.820 & 0.968 \\
Random Forest & 0.974 & 0.949 & 0.963 \\
LSTM          & 1.053 & 1.053 & 0.960 \\
Simulator     & 0.888 & 0.789 & 0.961 \\
\bottomrule
\end{tabular}
\label{tab:examplecomp}
\end{table}

The table \ref{tab:examplecomp} presents the performance metrics of several machine learning surrogate models. The MLP model achieved the best performance with an RMSE of 0.905, an MSE of 0.820, and an R-squared value of 0.968. These metrics indicate that the MLP closely approximates the simulator's predictions, which are considered the benchmark. The simulator itself recorded an RMSE of 0.888, an MSE of 0.789, and an R-squared value of 0.961, slightly outperforming the MLP in terms of error metrics, but not in the R-squared score. This suggests that while the simulator's outputs are marginally more precise, the MLP model offers superior predictive power in explaining the variance in the data.

The GP model also performed well, with an RMSE of 0.963 and an R-squared value of 0.963, indicating its reliability as a surrogate model. The random forest model exhibited slightly higher errors with an RMSE of 0.974 and an MSE of 0.949, but it matched the GP model in terms of R-squared value, suggesting a strong fit. However, the LSTM model, with the highest RMSE and MSE values (1.053), showed the least accuracy among the models, although it still maintained a reasonable R-squared value of 0.960.

The choice of surrogate model depends on the specific requirements of the application. For tasks requiring high accuracy in predicting soil temperature profiles, the MLP model is preferred due to its superior performance metrics. GP and random forest models are also viable options, particularly when interpretability and confidence estimation (as provided by GP) are essential. The LSTM, while slightly underperforming in accuracy, may be useful in capturing temporal dynamics in sequential data that other models might miss.
\subsection{Analysis of Predictive Uncertainty}
\begin{figure}[!htbp]
    \centering
    \includegraphics[width=1\textwidth]{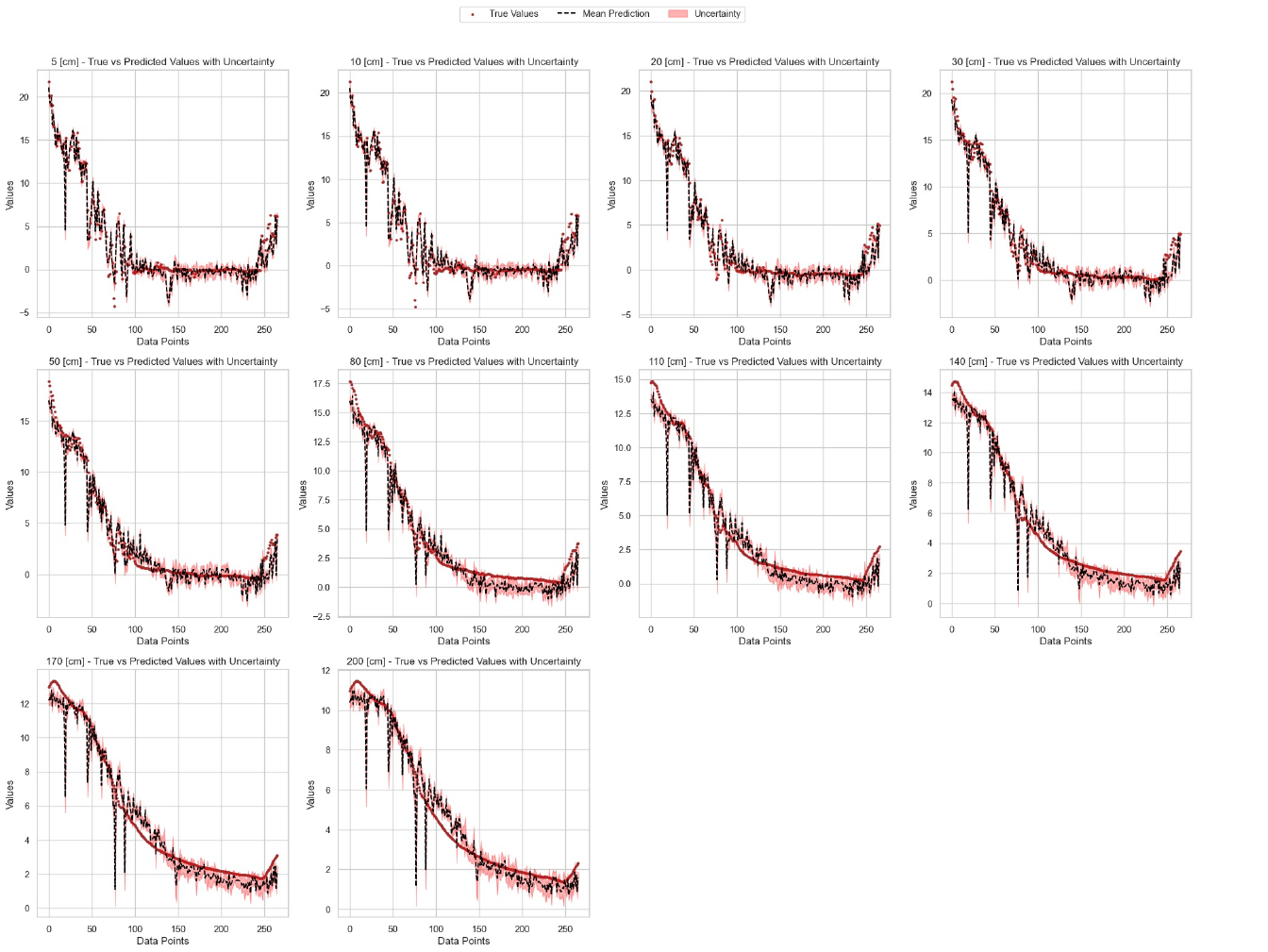}
    \caption{Predictive uncertainty of GP across depths.}
    \label{fig:GP}
\end{figure}

\begin{figure}[!htbp]
    \centering
    \includegraphics[width=1\textwidth]{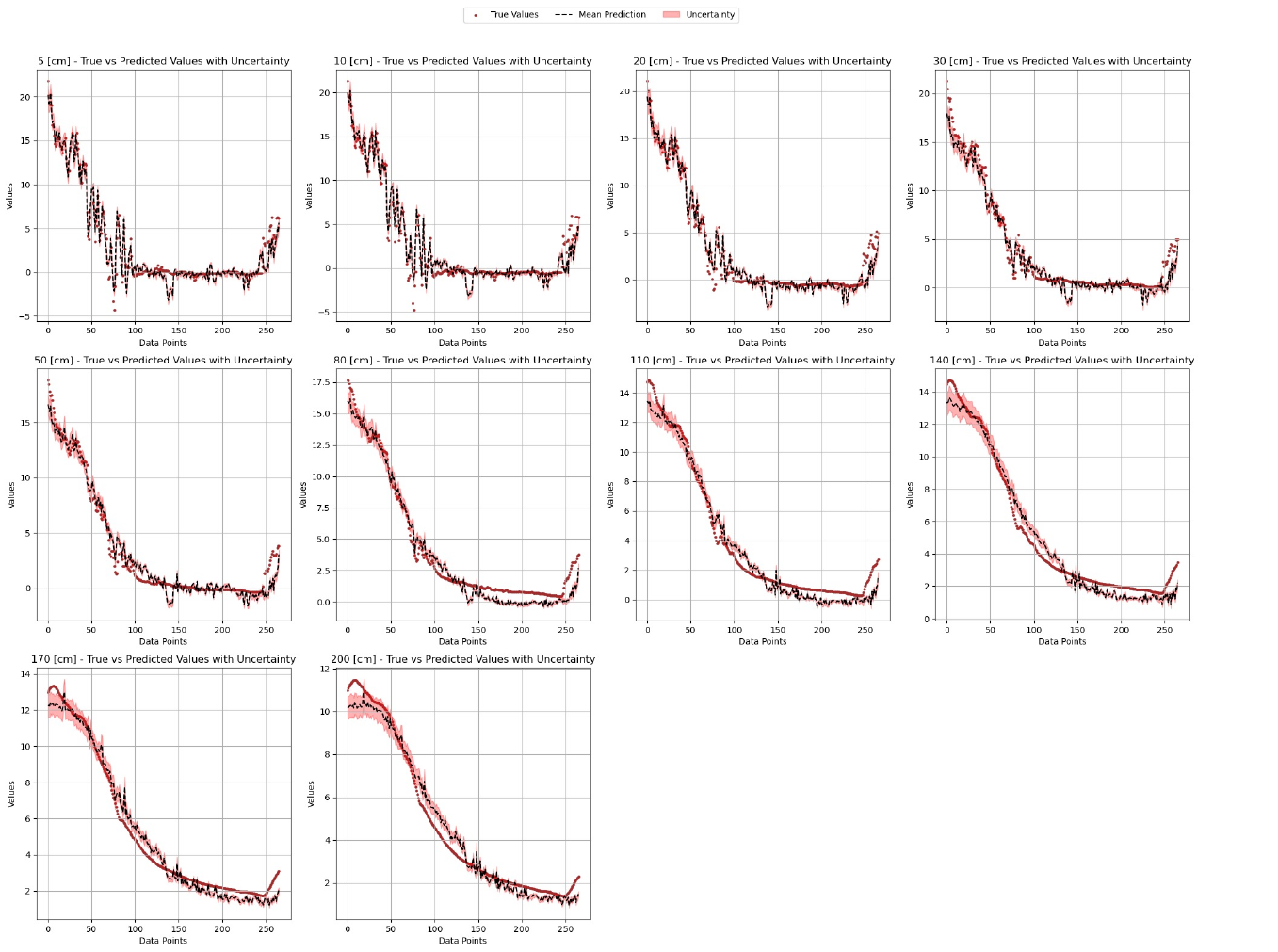}
    \caption{Predictive uncertainty of MLP across depths.}
    \label{fig:MLP}
\end{figure}

This section showcases the predictive uncertainty plots for both the GP model and the MLP model with Monte Carlo dropout across various depths. Figure \ref{fig:GP} demonstrates the GP model’s performance, while figure \ref{fig:MLP} illustrates the results for the MLP model.
The GP model provides a smooth representation of uncertainty with well-defined prediction intervals. In contrast, the MLP model exhibits detailed and variable uncertainty bands, reflecting the stochastic nature of the dropout process. The variability observed in the MLP model's uncertainty estimates can be attributed to the inherent randomness introduced by the Monte Carlo dropout technique.
At different depths, both models show varying performance. In shallower depths (5 cm to 50 cm), both models perform well, with mean predictions closely aligning with true values. However, the GP model generally exhibits narrower uncertainty intervals, indicating higher confidence in its predictions. As depth increases to intermediate levels (80 cm to 140 cm), both models show increased uncertainty. The GP model maintains consistent intervals, while the MLP model's intervals become wider and more variable, indicating difficulties in capturing the underlying dynamics.

In the deepest layers (170 cm to 200 cm), the GP model continues to provide reliable uncertainty estimates, whereas the MLP model's predictions become more erratic, with wider uncertainty bands reflecting increased prediction variability. This variability underscores the need for careful calibration when using Monte Carlo Dropout for uncertainty quantification in neural networks.

The built-in uncertainty estimates from GP regression offer a clear and consistent measure of predictive confidence, making the GP model particularly suitable for applications requiring precise uncertainty quantification. On the other hand, while effective, the Monte Carlo Dropout method introduces variability in the uncertainty estimates.
\subsection{Active Learning Outcomes}
Our experimental investigation yielded a remarkable finding in the efficiency of active learning approaches. While traditional modeling typically requires extensive historical data (in our case, a five-year dataset), our active learning strategies achieved comparable performance with significantly reduced data requirements.
\begin{table}[!htbp]
\caption{Active Learning using Predictive Uncertainty and Acquisition Functions}
\centering
\begin{tabular}{lllll}
\toprule
Method & Samples & RMSE & MSE & R-Squared \\
\midrule
Uncertainty & 600 & 2.4798 & 6.1497 & 0.7166 \\
UCB         & 400 & 2.4787 & 6.1444 & 0.7168 \\
EI          & 400 & 2.4789 & 6.1452 & 0.7168 \\
\bottomrule
\end{tabular}
\label{tab:active_learning}
\end{table}

The most notable aspect of our findings is the significant reduction in the number of required data points, all while maintaining strong predictive performance. Traditional modeling methods typically depend on extensive five-year historical datasets, which consist of thousands of data points. In contrast, our active learning techniques achieved impressive predictive results using only 400 to 600 strategically selected samples. 

Both UCB and EI demonstrated good efficiency, needing only 400 samples to reach performance metrics that would usually require years of historical data. This marks a substantial decrease in data requirements while still delivering high-quality predictions. The predictive uncertainty method, although requiring slightly more samples (600), also achieved comparable performance with significantly less data than conventional approaches. These findings have significant implications for geophysical simulations and predictions of soil temperature profiles:
\begin{itemize}
    \item Computational resource optimization: The ability to achieve accurate soil temperature predictions with only 400 carefully selected simulation points demonstrates substantial savings in computational resources. This is particularly valuable given the intensive computer requirements associated with traditional geophysical numerical simulations.
    \item Accelerated model development: The reduced number of simulations required enables faster development of surrogate models. Instead of running thousands of costly numerical simulations, strategically selecting 400 points through active learning provides an efficient path to developing reliable soil temperature prediction models. This acceleration is especially beneficial for geophysical applications where traditional simulations are computationally demanding.
    \item Scalable geophysical predictions: Organizations conducting geophysical simulations can significantly reduce their computational overhead while maintaining prediction accuracy. This efficiency gain is particularly relevant for scaling predictions across different geographical locations and soil depths.
\end{itemize}
This notable reduction in the number of required simulation points, while still maintaining strong predictive performance, represents a significant advancement in geophysical surrogate modeling. The ability to achieve results with hundreds of strategically selected points, instead of the thousands typically needed, highlights the powerful potential of active learning strategies in modern geophysical applications. This efficiency gain is particularly valuable in soil temperature prediction models, where computational resources are often a limiting factor.

These findings suggest that strategic sample selection through active learning could transform our approach to geophysical simulations, especially in scenarios where computational costs are high and simulation times are lengthy. This approach offers a promising pathway for developing reliable surrogate models that effectively balance computational efficiency with prediction accuracy in soil temperature profiling and related geophysical applications.
\subsection{Interpolation and Extrapolation Results}
We begin by assessing the interpolation capabilities of the surrogate models, making predictions at depths that were not part of the training domain. Table \ref{tab:interp_results} presents a summary of the interpolation performance of the GP and MLP models across various soil depths. The evaluation metrics include mean squared error, root mean squared error, R², and mean standardized log loss. Each target depth was predicted by withholding only that specific depth from the training data while including all remaining depths. For example, when evaluating predictions at 20 cm, the model was trained on measurements from 5 cm, 10 cm, 30 cm, 50 cm, 80 cm, 110 cm, 140 cm, 170 cm, and 200 cm. This procedure was repeated for every depth in turn, ensuring that the test depth was excluded but the rest of the profile was available for learning. In other words, interpolation assumes the model has access to information both above and below the target layer. For the MLP, predictive uncertainty was quantified using Monte Carlo  dropout,and the GP naturally provides closed-form posterior uncertainty through its kernel structure.

\begin{figure}[!htbp]
    \centering
    \includegraphics[width=1\textwidth]
    {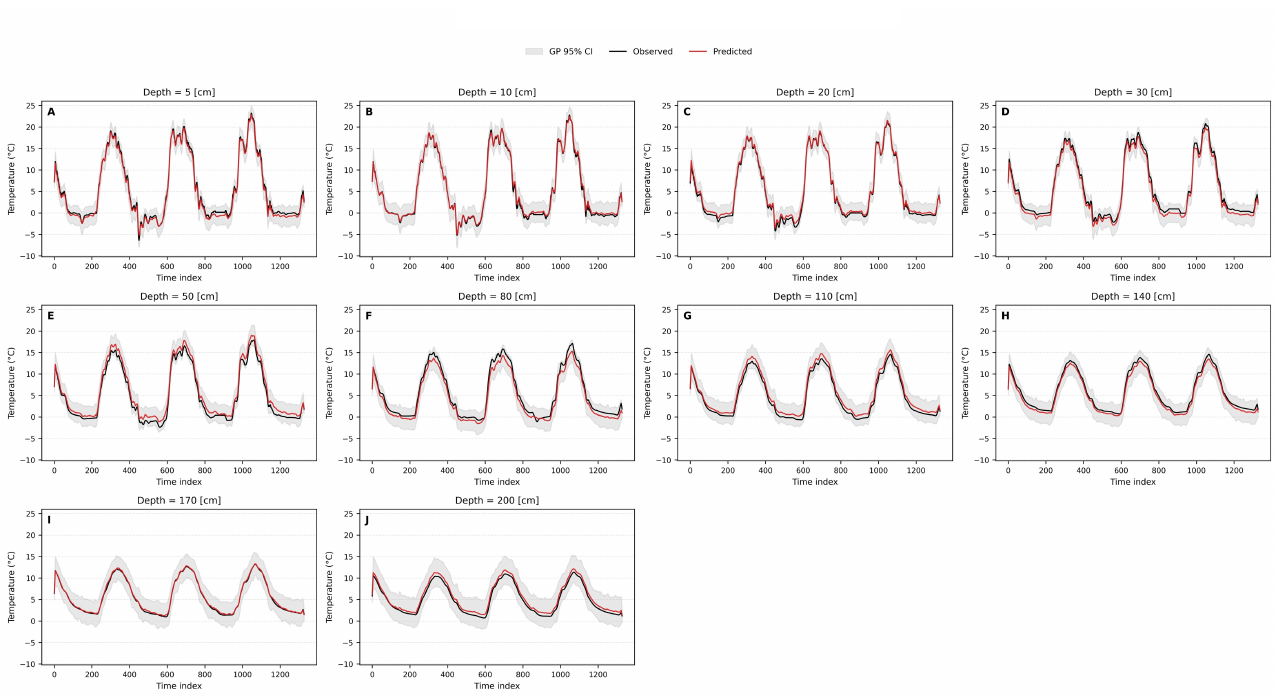}
    \caption{GP Interpolation performance across soil depths.}
    \label{fig:inter_gp}
\end{figure}

\begin{figure}[!htbp]
    \centering
    \includegraphics[width=1\textwidth]
    {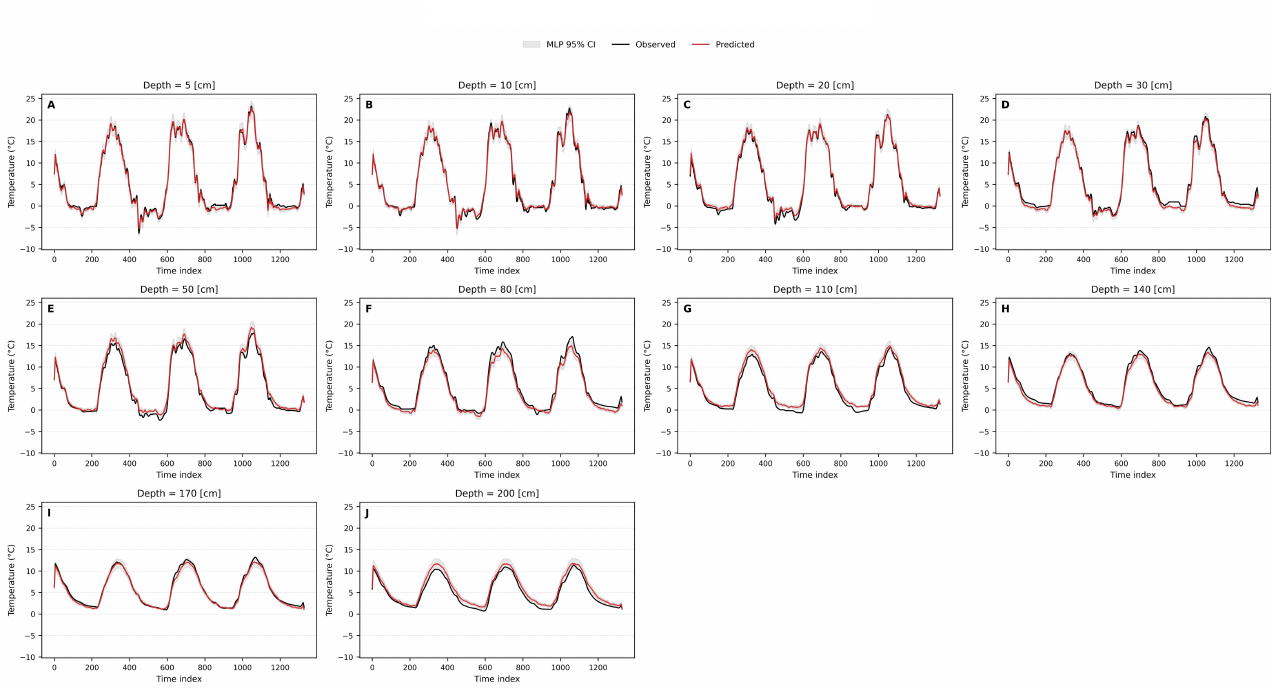}
    \caption{MLP Interpolation performance across soil depths.}
    \label{fig:inter_mlp}
\end{figure}

Figure \ref{fig:inter_gp} and \ref{fig:inter_mlp} represents the interpolation performance of the surrogate models across depths, with figure \ref{fig:inter_gp} showing the GP model and  figure \ref{fig:inter_mlp} showing the MLP model. Across all depths, both models demonstrate strong interpolation performance, with consistently high $R^2$ values and relatively low prediction errors. The GP achieves $R^2$ values above 0.96 at every depth and exceeds 0.99 at shallow layers (5--20 cm) as well as at 170 cm, indicating excellent fit when information from adjacent depths is available. The MLP shows similarly high coefficients of determination, generally above 0.98 in the upper layers and remaining above 0.92 even at deeper horizons. This confirms that both architectures are capable of reconstructing withheld depths when the surrounding profile structure is known.

In terms of point prediction accuracy (MSE and RMSE), the GP performs slightly better at most depths, particularly at 10 cm, 20 cm, 110 cm, and 170 cm, where it achieves lower error values than the MLP. The differences are modest in shallow layers but become more noticeable at intermediate depths such as 50 cm and 80 cm, where the GP maintains slightly lower or comparable error magnitudes. The MLP remains competitive at certain depths (e.g., 30 cm and 140 cm), but overall the GP exhibits more consistent accuracy across the full soil profile.

The most pronounced distinction between the models appears in the uncertainty-aware metric, the mean standardized log loss (MSLL). The GP maintains negative MSLL values across all depths, indicating well-calibrated predictive distributions that outperform a simple Gaussian baseline. In contrast, the MLP with Monte Carlo (MC) dropout exhibits substantially higher MSLL values at several depths (e.g., 30 cm, 50 cm, 80 cm, 110 cm, and 200 cm), including strongly positive MSLL at 110 cm.  While MC dropout provides a practical approximation to Bayesian uncertainty, it does not match the calibration stability of the GP’s analytically derived posterior distribution.

Overall, under interpolation conditions where information is available both above and below the target depth both surrogate models achieve high predictive accuracy. However, the GP demonstrates slightly more stable error behavior and substantially better uncertainty calibration across depths. This suggests that for smooth interpolation within the observed profile range, the GP provides a more reliable probabilistic surrogate, whereas the MLP delivers competitive point predictions but less consistent uncertainty estimates.

\begin{table*}[!htbp]
\caption{Interpolation performance of GP and MLP surrogates across soil depths}
\label{tab:interp_results}
\centering

\begin{tabular*}{\textwidth}{@{\extracolsep{\fill}}lcccccccc@{}}
\toprule
Depth [cm] & \multicolumn{4}{c}{GP} & \multicolumn{4}{c}{MLP} \\
\cmidrule(lr){2-5} \cmidrule(lr){6-9}
& MSE & RMSE & $R^2$ & MSLL & MSE & RMSE & $R^2$ & MSLL \\
\midrule
5   & 0.448 & 0.669 & 0.992 & -2.315 & 0.554 & 0.744 & 0.990 & -1.598 \\
10  & 0.267 & 0.517 & 0.995 & -2.310 & 0.534 & 0.731 & 0.990 & -1.243 \\
20  & 0.347 & 0.589 & 0.993 & -2.299 & 0.537 & 0.733 & 0.990 & -0.198 \\
30  & 0.733 & 0.856 & 0.984 & -2.028 & 0.692 & 0.832 & 0.985 & 1.275 \\
50  & 1.181 & 1.087 & 0.969 & -1.684 & 0.880 & 0.938 & 0.977 & 0.942 \\
80  & 1.177 & 1.085 & 0.963 & -1.595 & 1.006 & 1.003 & 0.968 & 1.101 \\
110 & 0.778 & 0.882 & 0.967 & -1.644 & 0.875 & 0.935 & 0.963 & 5.677 \\
140 & 0.499 & 0.706 & 0.974 & -1.672 & 0.435 & 0.660 & 0.978 & 0.765 \\
170 & 0.087 & 0.295 & 0.994 & -1.656 & 0.202 & 0.449 & 0.987 & -1.606 \\
200 & 0.498 & 0.706 & 0.957 & -1.394 & 0.874 & 0.935 & 0.924 & 1.737 \\
\bottomrule
\end{tabular*}

\end{table*}

\begin{figure}[!htbp]
    \centering
    \includegraphics[width=1\textwidth]
    {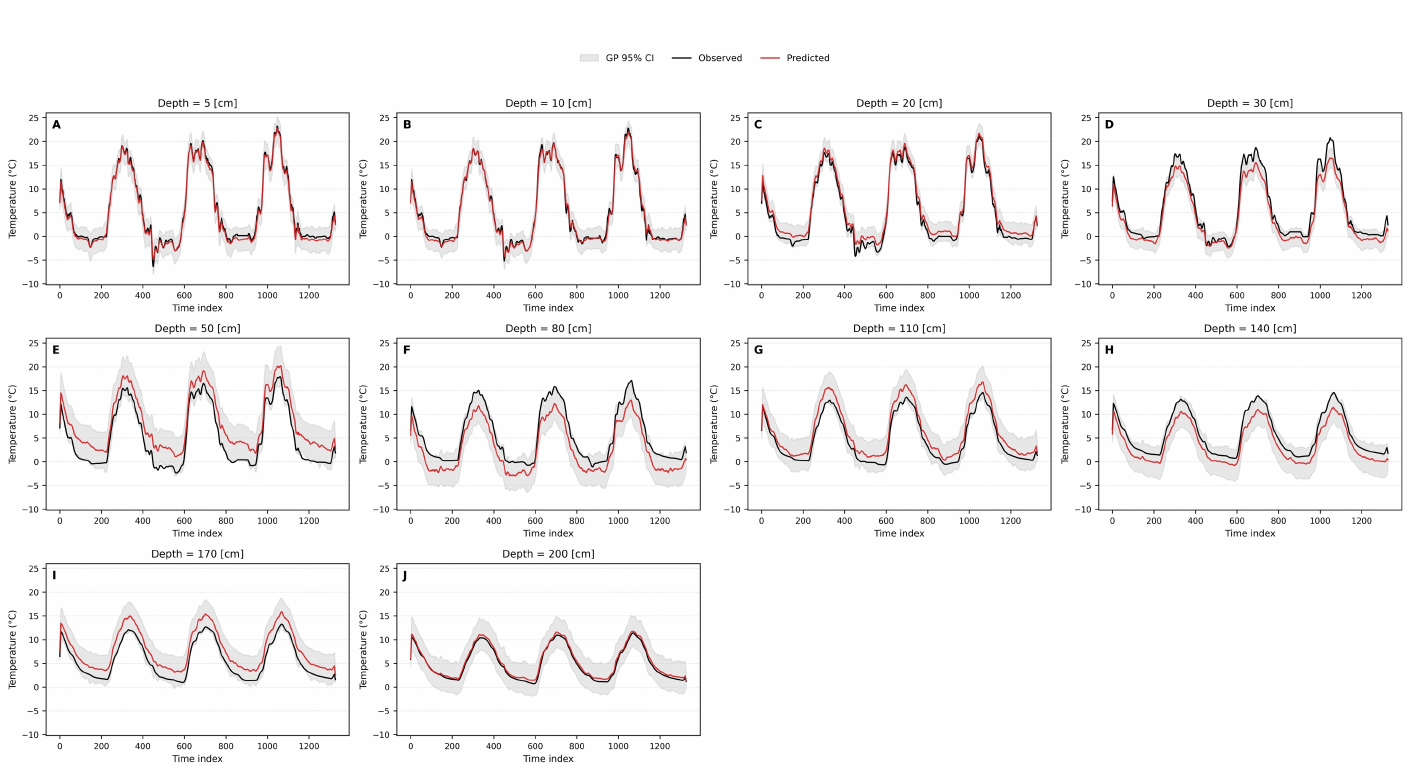}
    \caption{GP extrapolation performance across soil depths.}
    \label{fig:extra_gp}
\end{figure}

\begin{figure}[!htbp]
    \centering
    \includegraphics[width=1\textwidth]
    {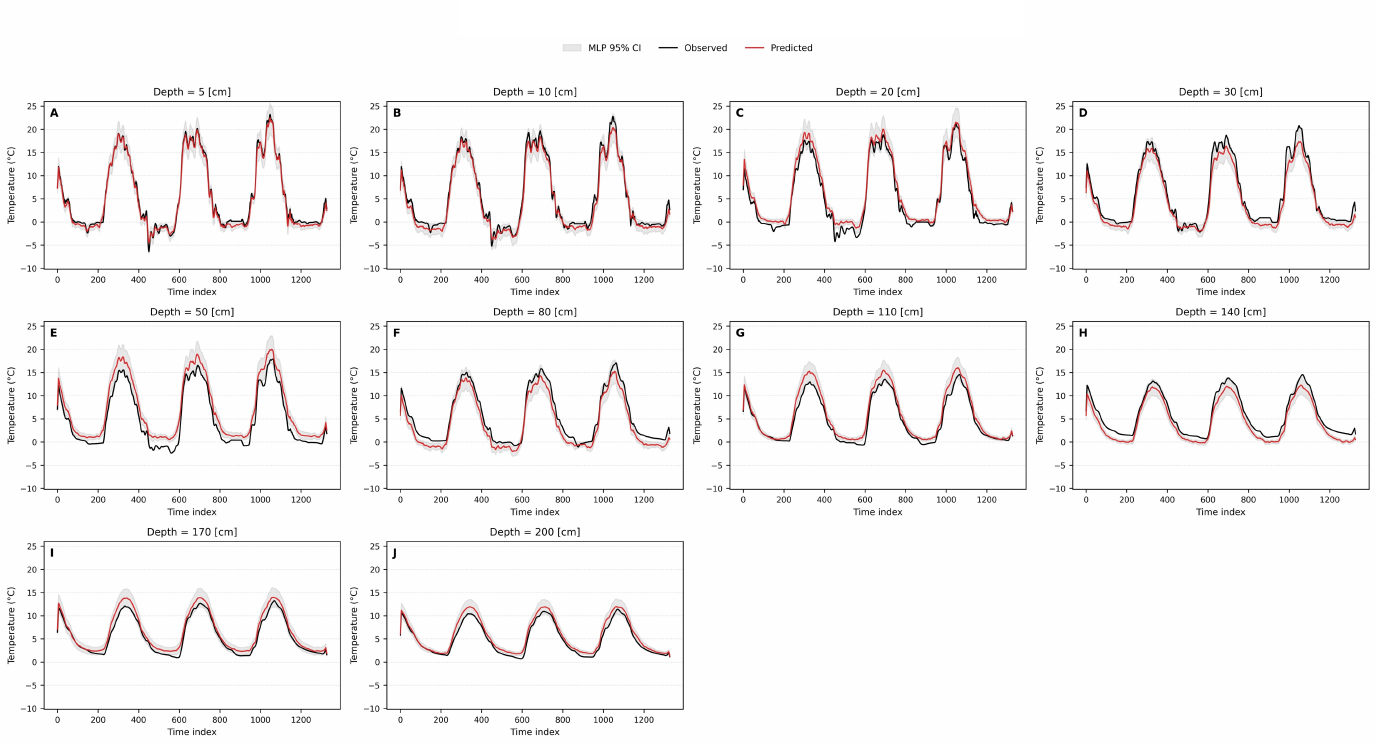}
    \caption{MLP extrapolation performance across soil depths.}
    \label{fig:extra_mlp}
\end{figure}

We next evaluate the extrapolation performance of the surrogate models, where the target depth lies outside the effective support of the training data. In contrast to interpolation, extrapolation requires the model to predict beyond the local information available from surrounding layers, making the task substantially more challenging. Table \ref{tab:extrap_results} summarizes the performance across all depths. Figure \ref{fig:extra_gp} and \ref{fig:extra_mlp} represents the extrapolation performance of the surrogate models across depths, with figure \ref{fig:extra_gp} showing the GP model and figure \ref{fig:extra_mlp} showing the MLP model.

As expected, both models exhibit a noticeable degradation in performance compared to interpolation. The GP maintains relatively strong predictive accuracy at shallow depths (5--30 cm) and at 200 cm, with $R^2$ values above 0.97 at 5 cm and 200 cm and close to 0.99 at 5 cm and 10 cm. However, performance deteriorates at intermediate depths, particularly between 50 cm and 170 cm, where $R^2$ drops to 0.664 at 170 cm and 0.723 at 50 cm. This indicates increasing difficulty in capturing vertical trends when the model must rely on longer-range structural assumptions encoded in the kernel.

The MLP shows a different behavior. While its shallow-depth performance is competitive, its extrapolation accuracy remains more stable than the GP at several intermediate depths. For example, at 170 cm, the MLP achieves an $R^2$ of 0.923 compared to 0.664 for the GP. Similarly, at 50 cm and 80 cm, the MLP maintains $R^2$ values above 0.86 and 0.91, respectively, outperforming the GP in these regions. This suggests that the MLP’s learned nonlinear representation may better capture global patterns across depths when extrapolating.

The Gaussian Process model consistently shows negative MSLL values across nearly all depths, indicating that its predictive distributions are better calibrated than those of a baseline Gaussian model, even in extrapolation scenarios. In contrast, the Multi-Layer Perceptron exhibits notably positive MSLL values at several depths, specifically 20 cm, 50 cm, 80 cm, and 140 cm, with particularly large values at 50 cm and 140 cm. Positive MSLL indicates poorly calibrated uncertainty, suggesting that the predicted variance does not adequately account for extrapolation errors. While Monte Carlo dropout provides approximate uncertainty estimates, it seems to be less reliable when the model is operating outside the range of the training data.

Overall, extrapolation exposes clearer differences between the two surrogate models. The MLP can achieve competitive or even superior point-prediction accuracy at certain intermediate depths, but its uncertainty estimates degrade substantially. The GP, while sometimes exhibiting reduced $R^2$ in deeper layers, maintains consistently well-calibrated uncertainty. These results highlight a trade-off: the MLP may better capture global nonlinear structure for point predictions under extrapolation, whereas the GP provides more reliable probabilistic behavior when predicting outside the observed depth range.

\begin{table*}[!htbp]
\caption{Extrapolation performance of GP and MLP surrogates across soil depths}
\label{tab:extrap_results}
\centering

\begin{tabular*}{\textwidth}{@{\extracolsep{\fill}}lcccccccc@{}}
\toprule
Depth [cm] & \multicolumn{4}{c}{GP} & \multicolumn{4}{c}{MLP} \\
\cmidrule(lr){2-5} \cmidrule(lr){6-9}
& MSE & RMSE & $R^2$ & MSLL & MSE & RMSE & $R^2$ & MSLL \\
\midrule
5   & 0.491 & 0.701 & 0.991 & -2.235 & 0.813 & 0.902 & 0.986 & -1.703 \\
10  & 0.610 & 0.781 & 0.989 & -2.274 & 1.547 & 1.244 & 0.972 & -1.551 \\
20  & 1.343 & 1.159 & 0.974 & -1.934 & 2.375 & 1.541 & 0.954 & 3.199 \\
30  & 3.369 & 1.835 & 0.927 & -0.816 & 2.556 & 1.599 & 0.945 & 0.065 \\
50  & 10.511 & 3.242 & 0.723 & -0.195 & 5.042 & 2.245 & 0.867 & 5.537 \\
80  & 7.996 & 2.828 & 0.746 & -0.228 & 2.548 & 1.596 & 0.919 & 2.439 \\
110 & 3.249 & 1.802 & 0.861 & -1.020 & 1.844 & 1.358 & 0.921 & 0.530 \\
140 & 4.202 & 2.050 & 0.783 & -0.738 & 2.208 & 1.486 & 0.886 & 8.078 \\
170 & 5.127 & 2.264 & 0.664 & -0.393 & 1.178 & 1.086 & 0.923 & -1.111 \\
200 & 0.282 & 0.531 & 0.976 & -1.416 & 0.879 & 0.938 & 0.924 & -0.197 \\
\bottomrule
\end{tabular*}

\end{table*}

\section{Conclusion and future work}
This research effectively demonstrates the potential of machine learning-based surrogate models for accelerating computationally intensive geophysical simulations. The most notable finding is the significant reduction in computational time achieved by all surrogate models, with speedups ranging from 96.1\% to 98.9\% compared to the original Amanzi-ATS simulator. While the simulator typically requires approximately 400 seconds to complete a simulation, our surrogate models produce comparable results in just 4.5 to 15.8 seconds. Among these models, the MLP stands out as the most computationally efficient, achieving a total execution time of 4.568 seconds. Among the evaluated models, the MLP demonstrated superior overall performance with an RMSE of 0.905, MSE of 0.820, and R² score of 0.968, closely matching the simulator's accuracy while providing dramatically faster predictions. The GP model, while slightly less accurate in terms of error metrics, excelled in uncertainty quantification capabilities, providing consistent and well-calibrated uncertainty estimates across all soil depths compared to neural network approaches with Monte Carlo dropout.

Perhaps one of the most significant methodological contribution is the demonstration that active learning strategies can reduce data requirements from thousands of historical data points to merely 400-600 strategically selected samples. Both UCB and EI acquisition functions achieved strong performance metrics using only 400 samples, representing a paradigm shift in how geophysical surrogate models can be developed efficiently. This finding has profound implications for reducing the computational burden associated with generating training datasets for complex geophysical simulations. The research establishes that while both GP and MLP models perform exceptionally well for interpolation across the tested depth range, extrapolation beyond training conditions presents challenges, particularly at intermediate depths, highlighting the inherent difficulties of predicting soil temperature dynamics outside observed parameter spaces.

Future research directions should focus on investigating more sophisticated deep learning architectures, such as transformer-based models or graph neural networks, which could potentially capture more complex spatial relationships and improve extrapolation capabilities. Particular attention should be paid to architectures that can better handle the multi-scale nature of geophysical processes. Additionally, developing interpretable surrogate models that can provide insights into the underlying physical processes would bridge the gap between machine learning efficiency and scientific understanding through feature importance analysis and sensitivity studies. This work establishes a foundation for transforming computational geosciences by demonstrating that strategically designed surrogate models can achieve the dual goals of computational efficiency and predictive accuracy, ultimately democratizing access to sophisticated geophysical modeling capabilities and enabling real-time environmental monitoring and prediction systems.

\section{Acknowledgements}
We sincerely thank our colleagues for their guidance and support throughout this project. This work has been funded by the European Union – NextGenerationEU instrument and the Research Council of Finland under grant number 348811.

\bibliographystyle{unsrtnat}
\bibliography{references}  






\end{document}